\documentclass[letterpaper]{article}
\usepackage{aaai2027}
\usepackage[hyphens]{url}
\usepackage{graphicx}
\usepackage{natbib}
\usepackage{caption}
\usepackage{algorithm}
\usepackage{algorithmic}
\usepackage{amsmath}

\usepackage{xcolor}
\usepackage{booktabs}
\usepackage{amssymb}
\usepackage{mathtools}
\usepackage{amsthm}
\usepackage{newfloat}
\usepackage{listings}

\newtheorem{theorem}{Theorem}
\DeclareCaptionStyle{ruled}{labelfont=normalfont,labelsep=colon,strut=off}
\floatstyle{ruled}
\newfloat{listing}{tb}{lst}{}
\floatname{listing}{Listing}

\usepackage{booktabs}

\title{Mean-Field Reinforcement Learning for Large-Scale Populations}
\author{
    Weimin Yuan\textsuperscript{\rm 1},
    Dingwen Pan\textsuperscript{\rm 1},
    Hien Van Nguyen\textsuperscript{\rm 1},
    Yifei Zhu\textsuperscript{\rm 2},
    Dan Wang\textsuperscript{\rm 3},
    Han Yang\textsuperscript{\rm 4},
    Zhu Han\textsuperscript{\rm 1}\corresponding
}
\affiliations{
    \textsuperscript{\rm 1}University of Houston\\
    \textsuperscript{\rm 2}Shanghai Jiao Tong University\\
    \textsuperscript{\rm 3}Hong Kong University of Science and Technology\\
    \textsuperscript{\rm 4}Shenzhen Institute for Advanced Study, University of Electronic Science and Technology of China\\
    gin990820@gmail.com, hanzhu22@gmail.com
}

\begin{document}

\maketitle

\begin{abstract}
Addressing the robust guidance of large-scale stochastic swarm systems within unknown reward landscapes, existing control methodologies frequently struggle due to the curse of dimensionality and the accumulation of high-frequency stochastic noise associated with population scaling. This paper presents Leader-Follower Mean-Field Reinforcement Learning Control (MFRLC), an RL framework that integrates mean-field theory to achieve efficient regulation of the population via a single leader. By leveraging the mean-field approximation to decouple high-dimensional observations into scale-invariant macroscopic statistical features, we effectively circumvent the curse of dimensionality. This mechanism mitigates microscopic Brownian motion perturbations, thereby providing the leader with a fixed-dimensional and more stable macroscopic state representation. Furthermore, to address the challenges of sparse rewards and the control of inertial systems, the framework incorporates physics-informed potential-based reward shaping and Ornstein-Uhlenbeck exploration mechanisms. Empirical evaluations across diverse scenarios show that MFRLC converges in fewer training iterations and achieves a favorable return-effort trade-off, with competitive or lower control costs and better task success, while exhibiting robust scalability and scale generalization capabilities.
\end{abstract}

\section{Introduction}

In large-scale multi-agent systems (MAS), achieving robust coordination and precise regulation constitutes an objective for advancing autonomous intelligence \cite{wang2020breaking}, with applications spanning reconfigurable drone swarms, adaptive urban traffic management, and macro-economic stabilization \cite{debie2023swarm, chen2024fast, liu2023multi}. However, mainstream reinforcement learning (RL) frameworks exhibit structural misalignment at this scale. As the population scales from dozens to hundreds or thousands of agents, the state-action representation undergoes a combinatorial explosion, confronting the learning process with high-dimensional optimization challenges. The resulting pressure on function approximation frequently leads to training instability and prohibitive computational overhead. Furthermore, in a large population system, subtle local perturbations may propagate and destabilize the global system dynamics, which hinders the acquisition of robust control policies \cite{zhang2020robust}. More critically, finite-scale RL formalizations fail to maintain stationarity in the continuous large-population limit, as endogenous non-stationarity induced by feedback from the population distribution systematically violates standard training assumptions. This creates a fundamental gap in developing robust, scalable technical foundations for future MAS.

Mean Field Games (MFG) address this scalability challenge by reducing microscopic agent interactions to a representative agent coupled with a global population density \cite{lasry2007mean}. This abstraction reformulates the intractable joint state-action modeling into a tractable single-agent problem interacting with distributional dynamics \cite{mondal2022can, yongacoglu2024mean}. Consequently, joint state-action modeling, which typically suffers from combinatorial explosion as the population size increases, is reformulated into a mean field term as a macroscopic proxy for the population \cite{mondal2022can, ruthotto2020machine, yongacoglu2024mean}. This transformation fundamentally circumvents the non-scalability barrier inherent in finite-scale multi-agent formulations, thereby highlighting a critical distinction between description and intervention, specifically the transition from analyzing decentralized equilibria to actively regulating population dynamics. Specifically, beyond the analysis of decentralized equilibria within the mean-field limit, the primary objective lies in exerting controllable influence over population dynamics \cite{chen2020mean, fung2025mean}. Mean Field Control (MFC) formalizes this interventionist perspective by treating the mean field as a controllable entity to regulate the evolution of the individual state distribution, thereby indirectly influencing the behavior of all agents to steer collective behavior toward a desired objective \cite{bensoussan2018mean, bayraktar2025learning}.

Practical MFC deployment is often constrained by unknown global objectives \cite{yamamoto2024mean, cui2024partially}. In traffic management scenarios, for instance, central authorities typically lack an a priori explicit mapping defining the traffic flow distribution that minimizes congestion; instead, this relationship must be identified incrementally via system feedback following policy implementation.
However, some existing MFC formulations leak the target distribution at the modeling level \cite{lin2021alternating, kang2024game, hussein2022autonomous}, thereby bypassing the need for exploration and learning. Under conditions of objective uncertainty, the leader functions analogously to a Reinforcement Learning (RL) agent, necessitating the estimation and optimization of the objective through trial-and-error interactions \cite{zheng2025bi, tang2023autonomous}.
This creates two  related but distinct difficulties. First, at the modeling level, the transition kernel is endogenous: for a fixed leader action, followers adapt through potential-driven mean-field dynamics, so the next distribution is an active response rather than a passive state update. Second, at the learning level, the objective must be inferred while the leader explores; the visited distributional states therefore shift across episodes, changing the potential fields that govern follower motion. The leader must thus learn from scalar feedback while controlling a policy-dependent stochastic mean-field response.

\paragraph{Related Work}
Mean-field RL has been extensively studied, and we do not position our contribution as another generic combination of ``mean field + RL''.
A first line of work focuses on learning equilibria or social controls in mean-field games/control problems, including mean-field Q-learning, mean-field actor-critic, fictitious-play and mirror-descent variants, as well as recent offline and safety-oriented formulations \cite{carmona2023model, perrin2021mean, zeng2025learning, brunnbauer2024scalable, fung2025mean}.
These methods provide scalable tools for homogeneous large populations, but their primary objective is to learn the policy, equilibrium, or social optimum of the population itself under a specified mean-field model.
In contrast, our problem is one of external regulation: a single leader must learn how to steer an autonomously evolving stochastic population, while the global reward landscape is unknown and can only be accessed through scalar interaction feedback.
A closer line of work studies Stackelberg and major--minor mean-field systems.
\citet{dayanikli2025machine} formulate Stackelberg mean-field games in which a principal influences the mean-field Nash equilibrium and optimizes a population-dependent objective, and they solve the resulting bilevel problem through a single-level penalized reformulation.
\citet{cui2024major} develop major--minor mean-field control/MARL, where major agents and a mean field of minor agents are optimized within a cooperative MFC-MDP, and the high-level action can specify the minor-agent policy or joint state-action distribution.
These works establish important theoretical foundations for mean-field systems with influential agents.
Our setting differs in the operational constraints imposed on the leader.
The leader cannot prescribe follower policies, cannot solve or query the followers' Nash response, and does not know the reward functional or its gradient.
Instead, it only chooses its own physical control action, observes a post-transition population-level reward, and induces follower motion through stochastic, myopic, potential-driven McKean--Vlasov/FPK dynamics.
Thus, the follower population is treated as an autonomous black-box response kernel rather than as a controllable minor-agent policy.
Hierarchical RL and centralized MARL also introduce coordination or leadership mechanisms for multi-agent systems \cite{pateria2021hierarchical, lu2024centralized, hussein2022autonomous}.
However, these methods typically operate on finite populations and full joint observations whose dimensionality grows with the number of followers, which limits scalability and zero-shot transfer across population sizes.

To bridge the aforementioned gap, we propose Leader-Follower Mean-Field RL Control (MFRLC) to regulate large-scale populations under unknown global objectives. At the upper level, the leader is modeled as an RL agent tasked with maximizing long-term cumulative returns, relying solely on interaction feedback. At the lower level, the follower population is characterized as a MFG governed by underlying dynamics. By incorporating the macroscopic mean field, the response of the followers is internalized as an effective state transition kernel for the leader. This transformation mitigates the non-stationarity induced by population adaptation and establishes a tractable Markov Decision Process (MDP) defined over distributional statistics. Consequently, this formalization provides an analytical foundation for the controllability of distributional trajectories and facilitates the steering of collective behaviors toward socially desirable outcomes amidst the coexistence of strategic interactions and external interventions. Our contributions are summarized as follows:
\begin{itemize}
    \item A mean-field RL framework is formalized for scenarios characterized by unknown objectives. Leveraging mean-field representation to decouple macroscopic control from microscopic variations, this framework attenuates the non-stationarity arising from population adaptation, consequently maintaining robust scalability across large-scale settings.

\item The population dynamics system is formalized as a coupled interplay between McKean-Vlasov Stochastic Differential Equations (SDEs) and Fokker-Planck-Kolmogorov (FPK) evolution equations. To circumvent the exploration inefficiency inherent in sparse reward landscapes, the framework incorporates Ornstein-Uhlenbeck noise and Potential-Based Reward Shaping.

\item Empirical experiments demonstrate that the proposed method exhibits scalability and outperforms existing baselines in control tasks involving complex geometric constraints.
\end{itemize}

\section{Modeling Framework}

\subsection{System Model}

We consider a leader-follower system comprising a single \textbf{L}eader and $N$ homogeneous \textbf{F}ollowers. All agents operate within a $d$-dimensional continuous space $\mathcal{X} \subset \mathbb{R}^d$. Let the Leader's state at time $t \in [0, T]$ be denoted by $X_t^{L} \in \mathcal{X}$, which represents its physical position. The system also includes a population of $N$ exchangeable and rational Followers. The state of the $i$-th Follower is $X_t^{i,N} \in \mathcal{X}$, for $i = 1, \ldots, N$, where the $N$ denotes the finite $N$-agent system. The collective behavior of the Followers is captured by their empirical distribution at time $t$:
\begin{equation}
    \mu_t^N := \frac{1}{N} \sum_{i=1}^{N} \delta_{X_t^{i,N}} \in \mathcal{P}(\mathcal{X}),
\end{equation}
where $\delta_x$ denotes the Dirac measure centered at $x$, and
$\mathcal{P}(\mathcal{X})$ is the set of probability measures on $\mathcal{X}$.

In the mean-field limit, as $N \to \infty$, this empirical distribution $\mu_t^N$ converges to a deterministic distribution $\mu_t \in \mathcal{P}(\mathcal{X})$, and $\{ \mu_t \}_{t \in [0,T]}$ describes the macroscopic evolution of followers, governed by the FPK equation.

The environment features a static, unknown reward landscape, characterized by a function $R: \mathcal{X} \rightarrow \mathbb{R}$, where $R(x)$ denotes the reward associated with position $x$. It is entirely unknown to the leader and cannot be directly queried or differentiated. At each time step $t$, the mean reward obtained by the follower population (under the mean-field distribution $\mu_t$) is given by:
\begin{equation}
    \bar{R}_t := \int_{\mathcal{X}} R(x)\, \mu_t(\mathrm{d}x).
\end{equation}
The corresponding empirical mean reward for the $N$-agent system is defined as:
\begin{equation}
    \bar{R}_t^N := \frac{1}{N} \sum_{i=1}^{N} R\left(X_t^{i,N}\right).
    \label{eq:emr}
\end{equation}
This formulation bridges the mean-field representation and its finite-agent counterpart, providing a consistent measure of collective performance under unknown rewards.

\subsubsection{Follower Level}

\begin{figure}[t]
\begin{center}
\centerline{\includegraphics[width=\columnwidth]{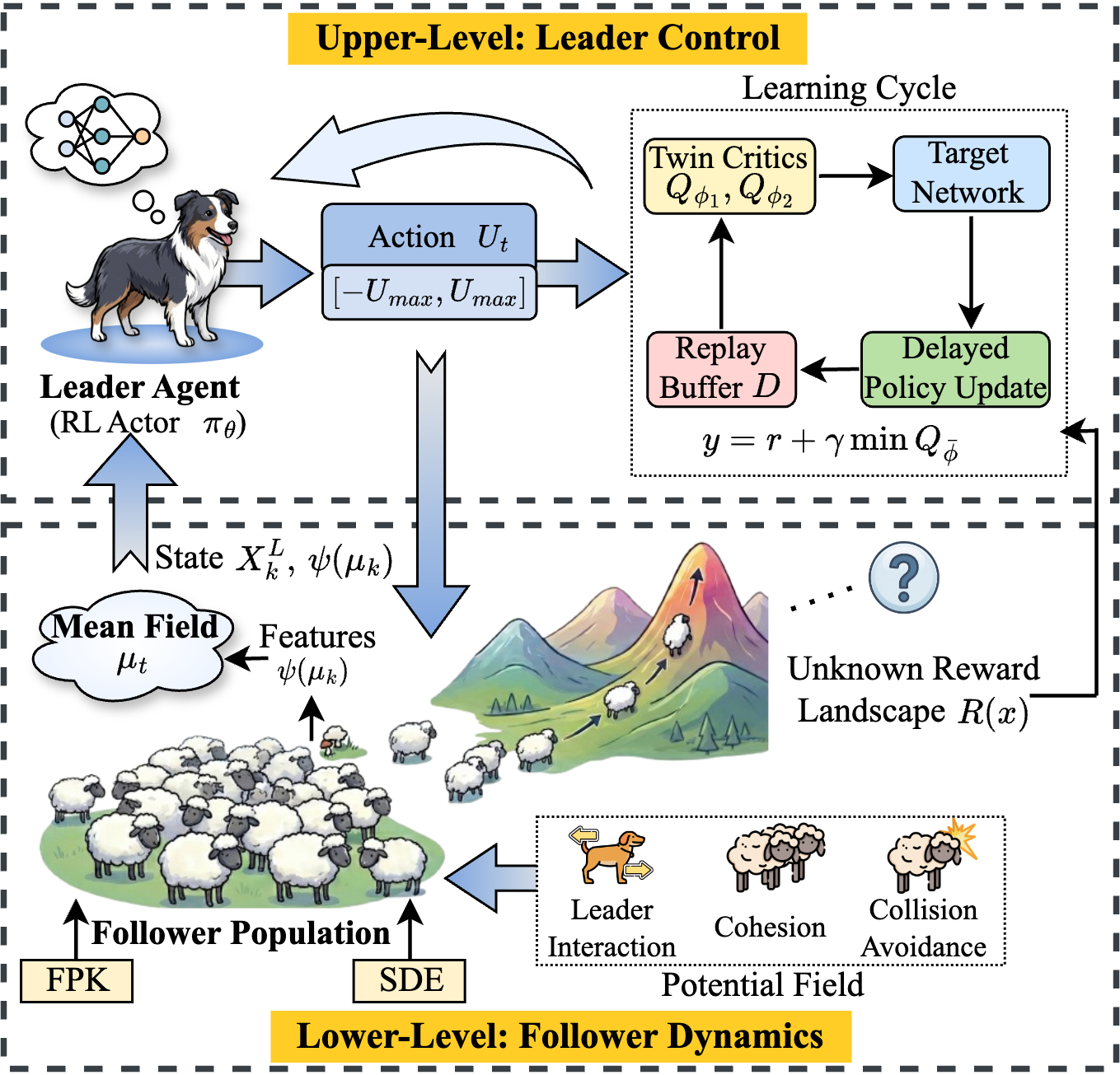}}
\caption{Schematic overview of the proposed MFRLC framework.}
\label{overall}
\end{center}
\vskip -0.2in
\end{figure}

The Followers can be seen as rational agents whose behavior is driven by a desire to optimize a set of objectives. Given the Leader's trajectory and the current population distribution, each Follower adopts a myopic best-response strategy. These preferences are encoded by a potential function $V : \mathcal{X} \times \mathcal{X} \times \mathcal{P}(\mathcal{X}) \rightarrow \mathbb{R}$.  Formally, the potential $V$ at position $x$ is defined as:
\begin{equation}
    V(x, X_t^L, \mu_t) = V_{\text{g}}(x, X_t^L) + V_{\text{c}}(x, \mu_t) + V_{\text{col}}(x, \mu_t, X_t^L).
    \label{eq:potential_V}
\end{equation}
The components are defined as follows (see also Appendix~\ref{potential}):
\begin{itemize}
    \item $V_{\text{g}}(x, X_t^L)$ (\textbf{Guidance Potential}): Represents the long-range interaction with the Leader. It models the follower's drive to either track or maintain a strategic distance from the Leader, corresponding to the ``fear'' or ``attraction'' forces.

    \item $V_{\text{c}}(x, \mu_t)$ (\textbf{Cohesion Potential}): Encodes the herding instinct. It depends on the first moment of $x$ with the distribution $\mu_t$, creating a global attractive force that pulls agents towards the population's center of mass to maintain swarm integrity.

    \item $V_{\text{col}}(x, \mu_t, X_t^L)$ (\textbf{Collision Avoidance Potential}): A unified short-range repulsive potential ensuring safety. It penalizes overcrowding by aggregating two physical constraints: i) \textit{internal exclusion}, which prevents overlaps among followers (dependent on $\mu_t$), and ii) \textit{leader avoidance}, which maintains a hard safety margin from the Leader.
\end{itemize}

Given this potential, the instantaneous velocity $a_t^{i, *}$ for Follower $i$ is to move in the direction of descent of $V$:
\begin{equation}
    a_{t}^{i, *} = - \nabla_x V \bigl( X_t^{i, N}, X_t^L, \mu_t^{N} \bigr).
    \label{eq:des_V}
\end{equation}

The dynamics of the $i$-th Follower are thus described by an SDE, where the drift term is given by their optimal control and is perturbed by noise:
\begin{equation}
\begin{aligned}
\mathrm{d}X_t^{i,N}
&= a_t^{i,*}\,\mathrm{d}t
   + \sigma\,\mathrm{d}W_t^{i} \\
&= -\nabla_x V\bigl(
   X_t^{i,N}, X_t^{L}, \mu_t^{N}
   \bigr)\,\mathrm{d}t
   + \sigma\,\mathrm{d}W_t^{i}.
\end{aligned}
\end{equation}
where $\sigma > 0$ is the noise intensity, and $W_t^i$ are independent $d$-dimensional Brownian motions.

In the mean-field limit, as $N \to \infty$, the empirical distribution $\mu_t^N$ converges to a deterministic density $\mu_t \in \mathcal{P}(\mathcal{X})$. This limiting distribution is governed by the FPK equation:
\begin{equation}
\begin{aligned}
\partial_t \mu_t(x)
&= \nabla_x \cdot \left(
\mu_t(x)\nabla_x V(x,X_t^L,\mu_t)
\right) \\
&\quad + \frac{\sigma^2}{2}\,\Delta_x\mu_t(x),
\qquad x\in\mathcal{X},\; t\in(0,T].
\end{aligned}
\label{eq:fpk}
\end{equation}
where $\nabla_x \cdot$ denotes the divergence operator, and $\Delta_x$ denotes the Laplace operator.
This equation describes the evolution of the follower density \cite{bogachev2022fokker}.

\subsubsection{Leader Level}

In continuous time, the leader’s position $X_t^L$ is governed by a deterministic control system:
\begin{equation}
    \mathrm{d}X_t^{L} = U_t\mathrm{d}t,
\label{eq:leader_cts_dyn}
\end{equation}
where $U_t \in \mathcal{U} \subset \mathbb{R}^d$ is the control action (velocity) selected at time $t$. The action space $\mathcal{U}$ is assumed to be bounded, e.g., $\|U_t\|_\infty \le U_{\max}$.

From the Leader's perspective, the full state of the system is the pair: $\hat{s}_t = \left( X_t^L,\, \mu_t \right),$
which comprises its own position and the entire follower distribution. However, the distribution $\mu_t \in \mathcal{P}(\mathcal{X})$ is an infinite-dimensional object. This renders the full state $\hat{s}_t$ computationally intractable for any practical control algorithm. To obtain a tractable finite-dimensional representation, we introduce a feature map $\psi : \mathcal{P}(\mathcal{X}) \rightarrow \mathbb{R}^p$
that extracts $p$ salient statistical features from the distribution. Consequently, the Leader's information state $s_t$ at time $t$ is defined as this finite-dimensional vector:
\begin{equation}
    s_t := \left( X_t^L,\, \psi(\mu_t) \right) \in \mathcal{S} \subset \mathbb{R}^{d + p}.
    \label{eq:leader_obs_sta}
\end{equation}

\subsection{Problem Formulation}
Based on the system model, the problem can be formulated as a bi-level MFC problem, where a single major agent (Leader) controls a large population of followers. The Leader acts as the decision-maker, while the Follower population evolves according to McKean-Vlasov dynamics.

\subsubsection{Lower-Level: Mean-Field Follower Dynamics}
The Followers, acting as the lower-level agents, form a mean-field $\{\mu_t\}_{t \in [0,T]}$ by optimally responding to a given Leader trajectory $\{X_t^L\}_{t \in [0,T]}$ (derived by integrating $U_t$ via (\ref{eq:leader_cts_dyn}).

In our system, the followers are myopically rational. At any instant $t$, the objective of a representative follower is to
minimize its instantaneous cost defined by the potential $V$, leading to a gradient-flow dynamics. As established in (\ref{eq:des_V}), the follower's optimal control (i.e., the optimal drift) is a gradient flow. Therefore, the follower-level problem is not a forward-looking optimization, the solution is the resulting dynamic evolution of the population. Given this optimal response (\ref{eq:des_V}), the evolution of the population distribution $\mu_t$ must satisfy the FPK presented in (\ref{eq:fpk}), subject to an initial condition $\mu_t(x)|_{t=0} = \mu_0(x)$.

Consequently, the lower-level dynamics are given by the unique solution to the FPK equation (\ref{eq:fpk}). For a given Leader trajectory $\{X_t^L\}_{t \in [0,T]}$ and initial distribution $\mu_0$, the population evolution is governed by a deterministic operator $\mathcal{G}$:
\begin{equation}
\{\mu_t\}_{t \in [0,T]} = \mathcal{G} \left( \{X_t^L\}_{t \in [0,T]}; \mu_0 \right).
\end{equation}
This operator encapsulates the complete dynamic response of the lower-level follower population. It effectively constitutes the complex, mean-field-driven environment against which the upper-level Leader must optimize.

\subsubsection{Upper-Level: Leader Markov Decision Process}
\label{subs_mdp}

To formulate a computationally tractable problem, we shift from the continuous-time representation to a discrete-time partially observable MDP (POMDP). We align the Leader's decision-making with the discrete time steps $k$ (with interval $\Delta t$). The Leader selects a discrete-time action $u_k \in \mathcal{U}$ at each step $k$, applying it as a piecewise-constant control $U_t = u_k$ for $t \in [k\Delta t, (k+1)\Delta t)$.

The Leader's objective is to learn an optimal policy $\pi^L_\theta$ by interacting with the lower-level mean-field environment to maximize a long-term cumulative reward. We treat the compressed observation as an approximate Markov state:
\begin{itemize}
    \item \textbf{State Space ($\mathcal{S}$):} The Leader's observable state at time step $k$ is a finite-dimensional vector $s_k \in \mathcal{S}$, defined as $s_k := \left( X_k^L,\, \psi(\mu_k) \right)$ (\ref{eq:leader_obs_sta}). Here $\psi(\mu_k)$ concatenates the first two moments of the follower distribution and a kernel-density estimate of the score $\nabla_x\log p_k$ of the follower density, evaluated at the follower centroid and inspired by \citet{angiuli2023deep} (Appendix~\ref{repre}).

    \item \textbf{Action Space ($\mathcal{U}$):} The action $u_k \in \mathcal{U} \subset \mathbb{R}^d$ is the control vector chosen by the Leader.

    \item \textbf{Transition Dynamics ($\mathcal{P}$):} The transition function $s_{k+1} \sim \mathcal{P}(\cdot | s_k, u_k)$ describes the system's evolution. This is the core challenge of our problem. The transition $s_{k+1} = \mathcal{T}(s_k, u_k)$ is deterministic (given the mean-field limit) but implicit and black-box to the Leader. $\mathcal{T}$ encapsulates the lower-level gradient-flow response, that is, the response operator which evolves $\mu_k \to \mu_{k+1}$, combined with the Leader's own dynamics $X_{k+1}^L = X_k^L + u_k \Delta t$. The Leader cannot access the analytical form of $\mathcal{T}$ (i.e., it does not know the FPK) and can only sample $s_{k+1}$ by interacting with this environment.
    \item \textbf{Reward Function ($\mathcal{R}$):} The reward $r_k = \mathcal{R}(s_k, u_k)$ is composed of two parts: a Goal Reward for guiding the followers, and an Action Cost. We define it based on the resulting state $s_{k+1}$ (which contains $\mu_{k+1}$) and the action $u_k$ taken:
    \begin{equation}
    r_k := \mathcal{R}(s_k, u_k, s_{k+1})
    = \underbrace{\int_{\mathcal{X}} R(x)\,\mu_{k+1}(\mathrm{d}x)}_{R_{\text{goal}}(s_{k+1})}
    -\underbrace{\lambda \|u_k\|^2}_{R_{\text{cost}}(u_k)} .
    \label{eq:reward}
    \end{equation}
    Here, $\lambda > 0$ is the control cost weight. The reward landscape $R(x)$ is unknown to the Leader. The Leader only observes the scalar value $R_{\text{goal}}$ at step $k+1$, which is approximated in practice by the empirical mean $\bar{R}_{k+1}^N$.

    \item \textbf{Discount Factor:} $\gamma \in [0, 1)$ is the discount factor, balancing immediate and future rewards.
\end{itemize}

The Leader's ultimate goal is to learn an optimal deterministic policy $\pi^L_\theta: \mathcal{S} \to \mathcal{U}$ that maximizes the expected total discounted return $J(\pi^L_\theta)$ over a finite horizon $K$:
\begin{equation}
\max_{\pi^L}J(\pi^L)
:= \mathbb{E}\Biggl[
\sum_{k=0}^{K-1} \gamma^k r_{k}
\Biggr].
\end{equation}

\section{Proposed Method}

To address the problem formulated in the previous section, we propose MFRLC, a computational framework that integrates particle-based simulation with model-free RL. Given the high dimensionality of the lower-level FPK equation and the unknown environmental reward landscape, MFRLC comprises three core components: 1) a finite-particle approximation of the mean-field dynamics; 2) a Twin Delayed DDPG (TD3) algorithm for Leader control \cite{fujimoto2018addressing}; and 3) a potential-based reward shaping mechanism for efficient exploration. The full algorithm is deferred to Algorithm~\ref{alg:SMF-RL} (Appendix~\ref{app:alg}) for clarity.

\subsubsection{Particle Approximation of Mean-Field Dynamics}

Solving the Leader's optimization problem requires evaluating the evolution of the follower distribution $\mu_t$. Since the FPK equation (\ref{eq:fpk}) is a partial differential equation defined over a high-dimensional state space, direct numerical integration is typically computationally prohibitive. We approximate the continuous density $\mu_t$ using a system of $N$ interacting particles. As $N \to \infty$, the empirical measure $\mu_t^N$ of this system weakly converges to $\mu_t$.

Specifically, we discretize the time horizon $[0, T]$ with a uniform time step $\Delta t$. For the $i$-th follower ($i=1,\dots,N$), the continuous-time dynamics are discretized using the Euler-Maruyama scheme. At time step $k$ (corresponding to time $t_k = k\Delta t$), the state update rule is given by:
\begin{equation}
X_{k+1}^{i} = X_k^{i} - \nabla_x \hat{V}(X_k^{i}, X_{k+1}^L, \mu_k^N) \Delta t + \sigma \sqrt{\Delta t}\, \xi_k^{i},\label{eq:particle_update}
\end{equation}
where $\xi_k^{i} \sim \mathcal{N}(0, I_d)$ represents independent standard Gaussian noise. Crucially, the gradient of the theoretical potential $V$ is replaced by its empirical counterpart $\hat{V}$, derived from the finite population $\mu_k^N$. This provides a tractable ``black-box'' environment for the upper-level learner. Consistent with (\ref{eq:potential_V}), the negative gradient term $\nabla_x \hat{V}$ aggregates the physical driving forces defined in the system model:
\begin{equation}-\nabla_x \hat{V} = \underbrace{F_{\text{g}}(X_k^i, X_{k+1}^L)}_{\text{Leader Interaction}} + \underbrace{F_{\text{c}}(X_k^i, \mu_k^N)}_{\text{Swarm Integrity}} + \underbrace{F_{\text{col}}(X_k^i, \mu_k^N, X_{k+1}^L)}_{\text{Collision Avoidance}},
\end{equation}
where $F_{\text{col}}$ accounts for interactions with other agents ($j\neq i$). This formulation ensures that the microscopic particle system reproduces macroscopic swarm behaviors, such as flocking, avoidance, and leader-following, without requiring the Leader to know the form of the underlying control laws.

\subsubsection{Deep Reinforcement Learning for Leader Control}
Our framework consists of a deterministic policy network (Actor) $\pi_\theta: \mathcal{S} \to \mathcal{U}$ and two critic value networks (Critics) $Q_{\phi_1}, Q_{\phi_2}: \mathcal{S} \times \mathcal{U} \to \mathbb{R}$.

\paragraph{Network Architecture and Critic Update} During training, the Leader interacts with the environment, and the transition tuples $(s, u, r, s')$ are stored in an experience replay buffer $\mathcal{D}$. The Critics are updated by sampling mini-batches from $\mathcal{D}$ to minimize the Bellman error. To enhance stability, the target value $y$ is computed using \textit{Clipped Double Q-Learning} and target policy smoothing:
\begin{equation}
\begin{aligned}
y
&= r + \gamma \min_{j=1,2}
Q_{\bar{\phi}_j}\Bigl(
s',\pi_{\bar{\theta}}(s')+\epsilon
\Bigr), \\
\epsilon
&\sim
\text{clip}\Bigl(
\mathcal{N}(0,\sigma_{\text{TD3}}^{2}),
-c,c
\Bigr).
\end{aligned}
\end{equation}
where $\bar{\theta}$ and $\bar{\phi}$ denote the parameters of the target networks.
The parameters of both critics are then updated by minimizing the mean squared error (MSE) loss:
\begin{equation}
    \mathcal{L}_{\text{critic}}(\phi_i) = \mathbb{E}_{(s, u, r, s') \sim \mathcal{D}} \left[ \left( Q_{\phi_i}(s, u) - y \right)^2 \right], \quad i=1,2.
\end{equation}

\paragraph{Actor Update and Exploration}
The Actor aims to maximize the expected return by solving $\max_\theta \mathbb{E}[ Q_{\phi_1}(s, \pi_\theta(s)) ]$. To ensure stable updates, TD3 employs a \textit{delayed update} strategy: the actor and target networks are updated less frequently than the critics (e.g., once every $d_{\text{delay}}$ critic steps). The objective is to minimize the following loss:
\begin{equation}
    \mathcal{L}_{\text{actor}}(\theta) = -\mathbb{E}_{s \sim \mathcal{D}} \left[ Q_{\phi_1}(s, \pi_\theta(s)) \right].
\end{equation}

A major challenge in physical control tasks is that standard white noise exploration often leads to jittery trajectories that fail to effectively cover the state space. To address this, we incorporate temporally correlated noise modeled by an Ornstein-Uhlenbeck (OU) process \cite{catak2026ornstein}. The exploration action is given by:
\begin{equation}
    u_k^{\text{exp}} = \text{clip}\left( \pi_\theta(s_k) + \alpha_k\eta_k, \, -U_{\max}, \, U_{\max} \right),
    \label{eq:ou}
\end{equation}
where the noise $\eta_k$ evolves according to the discrete OU equation $\eta_{k+1} = \eta_k + \theta_{\text{ou}} (\bar{\eta} - \eta_k) + \sigma_{\text{ou}} \zeta_k$, with $\zeta_k$ being standard Gaussian noise. $\alpha_k$ is a decaying exploration scale that gradually anneals the noise magnitude during training. This introduces inertia into the exploration strategy, enabling the Leader to generate coherent trajectories to discover sparse rewards in the complex landscape. (see Appendix~\ref{app:ou_exploration})

\subsection{Potential-Based Reward Shaping}
In the absence of priori knowledge regarding the reward landscape $R(x)$, relying solely on sparse goal-achievement rewards results in poor sample efficiency. To guide the learning process without altering the underlying optimal policy, we incorporate \textit{Potential-Based Reward Shaping (PBRS)}. We augment the extrinsic environmental reward $r_k$ (\ref{eq:reward}) with a shaping term $F$ derived from (\ref{eq:emr}). Let $\Psi(s_k) = \bar{R}^N_k$ directly using the observable population performance metric:
\begin{equation}
\tilde r_k = r_k(s_k, u_k) + \beta \left[ \gamma\Psi(s_{k+1}) - \Psi(s_k) \right],
\end{equation}
where $\beta$ is a scaling factor. As proven in \cite{ng1999policy}, adding this potential-based term fundamentally amounts as shifting the value function initialization without altering the optimal policy $\pi^*$. Notably, $\Psi(s_k)$ depends strictly on the current  configuration and does not incorporate any look-ahead information about the unvisited reward landscape $R(x)$. Further theoretical justifications regarding information leakage and invariance are detailed in Appendix~\ref{prbs}.

\section{Experiments}
To validate the effectiveness and robustness of the proposed MFRLC framework in regulating large-scale populations within unknown reward landscapes, a systematic evaluation is conducted across multiple continuous control benchmarks. The experimental design addresses three core research questions: \textbf{RQ1)} whether the Leader can stably steer a population exhibiting rational response dynamics toward high-return regions within environments characterized by sparse and a priori unknown reward signals (Guidance Capability); \textbf{RQ2)} whether the mean-field approximation demonstrates distinct computational advantages over standard reinforcement learning baselines as the population size scales (Scalability); and \textbf{RQ3)} the impact of potential-based reward shaping and time-correlated OU exploration noise on performance (Efficiency). The mean-field representation ablation studies and generalization experiments are reported in Appendices~\ref{repre} and~\ref{gene}.

\subsection{Experimental Setting}

Built upon Reynolds' Boids model and the classic shepherding problem \cite{reynolds1987flocks, hussein2022autonomous, lin2021alternating}, the simulation environment encompasses four distinct sub-tasks: (i) \textit{Static Target Guidance}, requiring the aggregation and migration of the swarm toward optimal zones within multi-modal reward landscapes; (ii) \textit{Swarm Pushing}, involving the physical propulsion of followers to designated targets; (iii) \textit{Obstacle Navigation}, characterized by the presence of impenetrable barriers within the environment; and (iv) \textit{3D Spatial Guidance}, extending the multi-reward migration challenge into a three-dimensional volumetric space. To establish performance benchmarks, the proposed approach is rigorously evaluated against established deep RL algorithms, including DDPG \cite{lillicrap2015continuous}, DQN \cite{mnih2015human}, TD3, and SAC \cite{haarnoja2018soft}. (Implementation details are provided in Appendix~\ref{implement detail}.)

\subsection{Results and Analysis}

\begin{figure*}[h!]
    \centering
    \includegraphics[width=\textwidth]{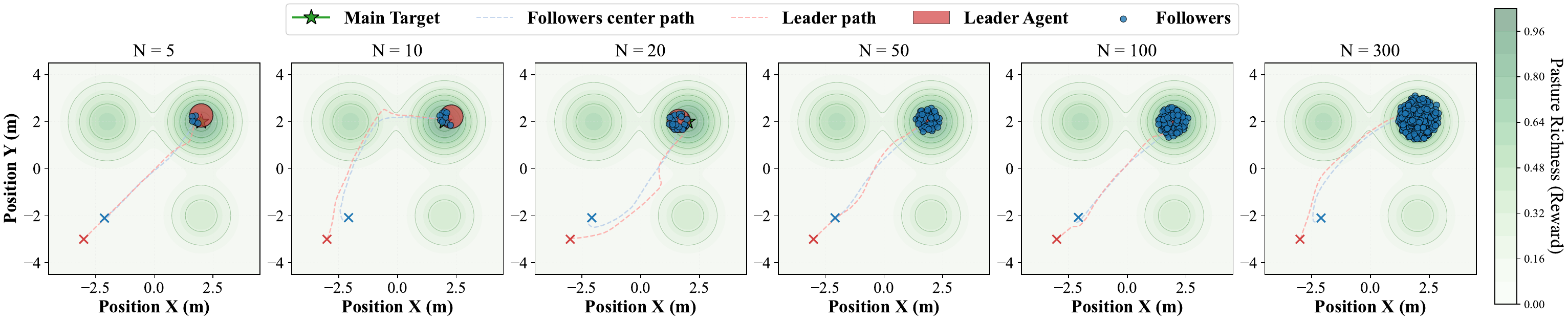}
    \vspace{-4mm}
    \caption{Visualization of trajectories across varying population scales.}
    \label{fig:sec1}
\end{figure*}

\paragraph{Global Exploration} In unknown and multi-reward landscapes, the Leader demonstrates global exploration capabilities that transcend local gradients. Visualizations (Fig.~\ref{fig:sec1} and Figs.~\ref{fig:sec3}--\ref{fig:sec4}) show that the proposed framework effectively guides the population to the primary target, even within 3D spaces or environments constrained by obstacles. In specific instances (e.g., Fig.~\ref{fig:sec1}, $N=10$), the Leader may exhibit transient attraction toward suboptimal local maxima. However, by leveraging direct influence over the environmental potential field coupled with OU exploration noise, the Leader actively destabilizes these local equilibria. Through positional adjustments that reshape the potential landscape, the agent effectively extracts the inertia-bound population from local optima, subsequently redirecting the swarm toward the global optimum. This behavioral pattern corroborates the Leader's capacity to exploit control authority over lower-level physical dynamics to maximize long-term returns in the presence of non-convex objectives.

\begin{figure*}[h!]
    \centering
    \includegraphics[width=\textwidth]{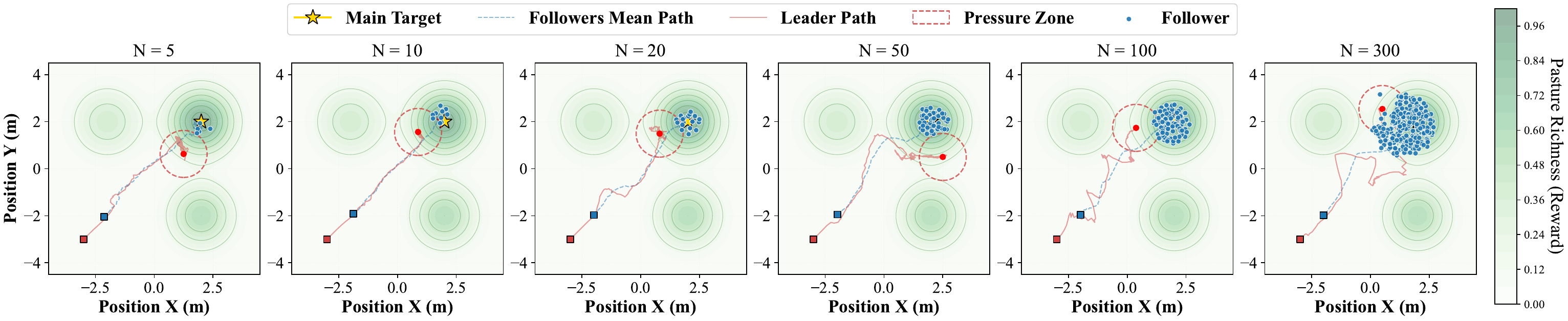}
    \vspace{-2mm}
    \caption{Visualization of shepherding trajectories across varying population scales.}
    \label{fig:sec2}
\end{figure*}

In the shepherding scenario, trajectory visualizations reveal distinct scale effects, as shown in Fig.~\ref{fig:sec2}. At smaller population sizes, the Leader exhibits smoother trajectories characterized by lower path curvature. Conversely, as $N$ increases, the trajectories display intensified fluctuations and frequent fine-tuning maneuvers. A larger population implies more pronounced mean-field inertia and complex internal interactions. Consequently, identical control inputs from the Leader are nonlinearly amplified through the coupling of cohesion, collision avoidance, and stochastic perturbations. This makes the swarm boundary and density sensitive to disturbances, necessitating higher-frequency corrective actions to maintain formation integrity and directional consistency. Furthermore, the natural diffusive tendency of the swarm, driven by Brownian motion, intensifies significantly with scale. To counteract this substantial entropy increase and preserve a compact formation, the Leader must inject greater control energy into the system, resulting in frequent boundary corrections. Such scale-dependent trajectory fluctuations do not indicate policy instability but rather represent adaptive adjustments executed by the Leader to sustain macroscopic order within a highly stochastic environment.

\begin{table}[t!]
\begin{center}
\begin{small}
\renewcommand{\arraystretch}{1.2}
\setlength{\tabcolsep}{4pt}
\begin{tabular}{lcccccc}
\toprule
\textbf{Method} & \textbf{N=5} & \textbf{N=10} & \textbf{N=20} & \textbf{N=50} & \textbf{N=100} & \textbf{N=300} \\
\midrule
Ours        & 0.20 & 0.23 & 0.42 & 0.24 & 0.09 & 0.22 \\
w/o OU      & 4.10 & 4.02 & 2.95 & 3.96 & 2.80 & 4.12 \\
w/o PBRS & 2.75 & 1.52 & 2.73 & 3.91 & 2.74 & 4.04 \\
\bottomrule
\end{tabular}
\caption{Ablation study under different numbers of followers. Final distance between the follower centroid and the primary target (lower is better), mean over 5 seeds.}
\label{tab:ablation}
\end{small}
\end{center}
\vskip -0.1in
\end{table}
\vspace{-1mm}

\vspace{-1mm}

\begin{figure*}[h!]
    \centering
    \includegraphics[width=\textwidth]{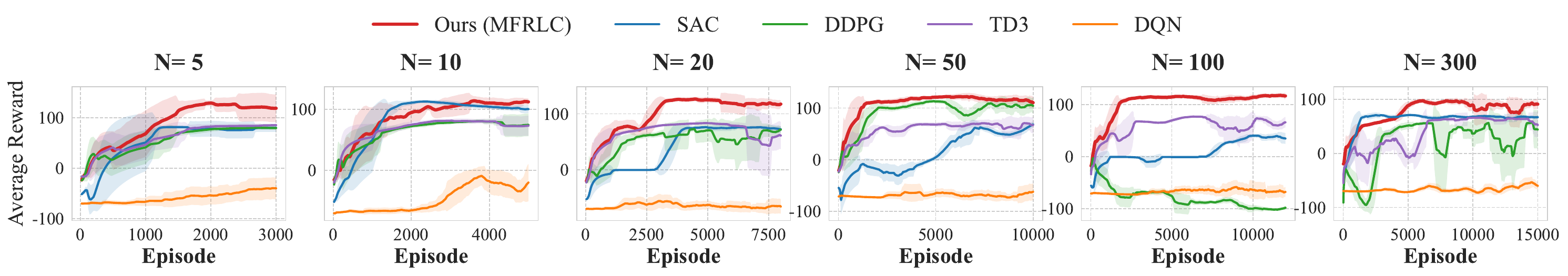}
    \vspace{-4mm}
    \caption{Training curves (mean episode return vs. episodes) of MFRLC and baseline models.}
    \label{fig:reward}
\end{figure*}

\paragraph{Scalability} The proposed approach manifests in two aspects: training computational scalability and scale generalization. By virtue of the mean-field approximation, the observation space of the Leader is decoupled into statistical features independent of the population size $N$, thereby allowing the algorithm to circumvent the curse of dimensionality prevalent in conventional RL during the training. Furthermore, the framework demonstrates zero-shot generalization. Specifically, a Leader policy trained exclusively under a highly sparse population configuration ($N=5$) is directly deployed to high-density scenarios ($N=300$) for inference. The Leader remains capable of accurately capturing macroscopic distributional shifts and successfully guiding the large-scale population to converge upon the target region (see Appendix~\ref{gene}). This evidence substantiates that the Leader learns a generic control strategy targeting population distribution evolution rather than microscopic control laws tailored to specific individuals, thereby embodying intrinsic scale invariance.

\paragraph{Comparison with Baselines} Figure~\ref{fig:reward} illustrates the comparative learning dynamics across varying population sizes, demonstrating that MFRLC consistently outperforms the baselines in terms of both convergence rate and asymptotic return. While DDPG and TD3 acquire relatively effective guidance strategies in low-density settings ($N=5, 10$), their learning curves exhibit oscillation and high variance as the number of Followers increases, particularly when $N \ge 100$. This instability underscores the limitation of standard RL in effectively managing stochastic noise within large-scale particle systems. Conversely, MFRLC maintains a smooth and monotonically increasing reward curve even in high-entropy environments where $N=300$. These results validate that extracting high-order distributional statistics via mean-field features provides the Leader with a dimension-invariant and dynamically stationary state representation.

Table~\ref{tab:follower_comparison} further compares control-energy efficiency across algorithms. Specifically, while baseline methods such as DQN and SAC achieve partial task success, their inferior evaluation returns imply a reliance on high-frequency oscillations and aggressive maneuvers, yielding prohibitive control energy expenditure. TD3 yields better cost values than MFRLC in some settings; however, TD3 tends to converge prematurely to proximal secondary peaks, thereby reducing path length and control effort at the expense of the global task success rate. Conversely, MFRLC incurs the necessary energy expenditure to steer the population out of these local basins of attraction toward the distant global optimum. Furthermore, consistency across different scales demonstrates that MFRLC not only optimizes physical energy consumption but also suppresses the severe perturbations commonly observed at the boundaries of high-density populations.

\paragraph{Ablation Study} Table~\ref{tab:ablation} shows the complete MFRLC framework consistently maintains task completion across all population scales. In contrast, the omission of either component leads to performance degradation. Specifically, the deterioration of the \textit{w/o PBRS} variant underscores the critical role of the potential field in providing dense gradient guidance. Without this mechanism, the Leader struggles to navigate the sparse reward landscape inherent to the task. Similarly, the failure of the \textit{w/o OU} variant highlights the necessity of temporally correlated exploration. Unlike uncorrelated standard Gaussian noise, the OU process induces consistent directional momentum. These results validate that both the shaped reward structure and the inertia-aware exploration mechanism are indispensable for robust mean-field control. We provide additional results in Appendices~\ref{repre}, \ref{comp}, \ref{gene}, and~\ref{time}, including an ablation study on mean-field representation, ablation analysis under identical state, and evaluations of generalizability and training efficiency.

\section{Conclusion}

This paper presents MFRLC, a framework that synergizes mean-field theory with RL to address the challenge of robustly guiding large-scale population systems within unknown reward landscapes. By grounding the state representation in mean-field approximation theory, the proposed method effectively decouples the decision-making process from the microscopic population size, thereby circumventing the curse of dimensionality inherent in RL for large-scale populations. Empirical evaluations demonstrate that this mean-field formalization not only exhibits superior convergence rates and asymptotic performance in complex tasks but also endows the policy with intrinsic scale invariance, enabling zero-shot generalization from sparse training scenarios to high-density deployment. Furthermore, ablation studies and control cost analyses confirm that the incorporated potential-based reward shaping and OU exploration mechanisms are pivotal for overcoming sparse rewards and achieving energy-efficient, compliant control. This framework establishes a scalable algorithmic paradigm for the analysis and design of large-scale hybrid control systems. Nevertheless, the present framework assumes homogeneous followers and a fixed reward landscape, leaving the extension to heterogeneous populations and adaptive or non-stationary objectives as promising directions for future research.

\bibliography{MFRLC_arXiv}

\setcounter{secnumdepth}{2}
\appendix
\setcounter{table}{0}\renewcommand{\thetable}{S\arabic{table}}
\setcounter{figure}{0}\renewcommand{\thefigure}{S\arabic{figure}}
\setcounter{equation}{0}\renewcommand{\theequation}{S\arabic{equation}}
\setcounter{algorithm}{0}\renewcommand{\thealgorithm}{S\arabic{algorithm}}

\section{Additional Results}
This section presents qualitative visualizations across various environmental configurations to assess the robustness of the proposed method regarding scalability and complex geometric constraints. The experiments encompass a range of swarm populations $N \in \{5, 10, 20, 50, 100, 300\}$.

\paragraph{Obstacle Navigation with Geometric Constraints} Performance evaluations were conducted in two representative obstacle environments: (1) a \textit{Funnel-shaped Obstacle}, characterized by a tapering channel; and (2) a \textit{Columnar Obstacle}, defined by vertical structures obstructing the direct path. All obstacles were modeled as impenetrable boundaries.

\begin{figure*}[h]
    \centering
    \includegraphics[width=\textwidth]{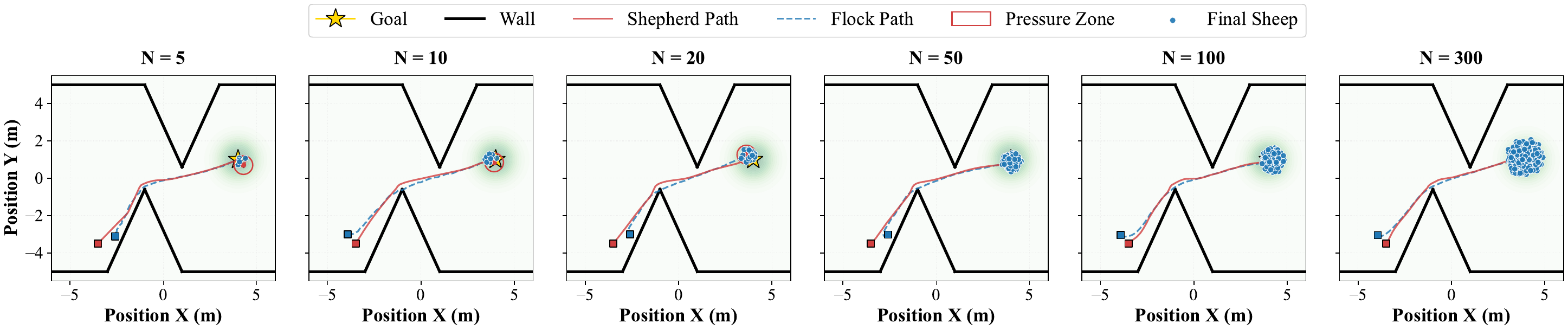}
    \caption{Visualization of trajectories across varying population scales (Funnel-shaped obstacle).}
    \label{fig:sec3}
\end{figure*}

\begin{figure*}[h!]
    \centering
    \includegraphics[width=\textwidth]{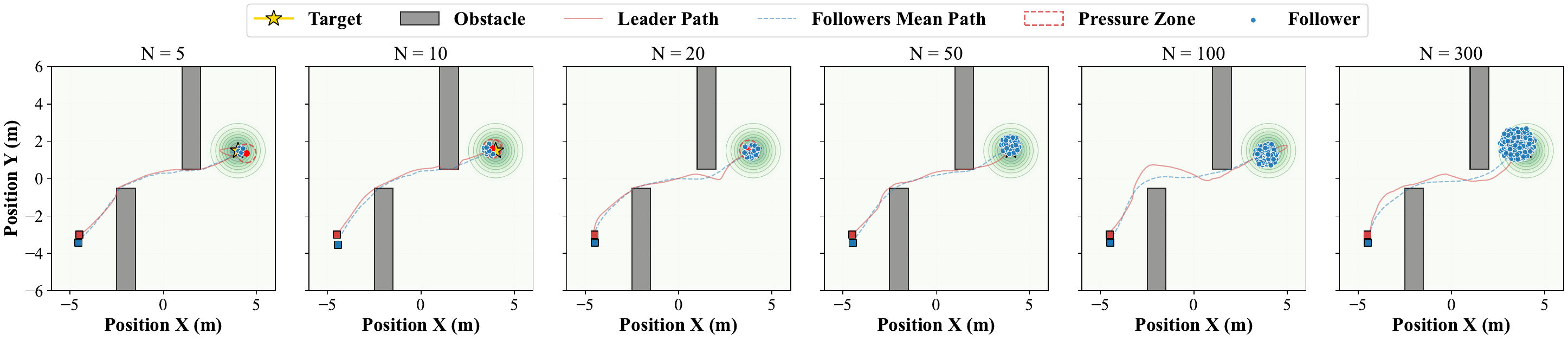}
    \caption{Visualization of trajectories across varying population scales (Columnar obstacle).}
    \label{fig:sec5}
\end{figure*}

The Leader and Followers are initialized in the bottom-left region, with the target reward zone located in the top-right. This configuration compels the swarm to traverse a narrow aperture at the center of the environment, imposing stringent requirements on formation control and collision avoidance strategies. As illustrated in Figs.~\ref{fig:sec3} and~\ref{fig:sec5}, the Leader exhibits effective navigation strategies across varying swarm sizes. When approaching narrow apertures, the Leader adjusts its trajectory to guide the swarm into a compact formation, facilitating safe passage through the bottleneck while avoiding boundary collisions. Even in high-density scenarios ($N=300$), the algorithm successfully coordinates the swarm through geometrically constrained regions. These results demonstrate the capability of the method to handle physical constraints induced by environmental geometry and maintain task consistency in long-horizon navigation.

\paragraph{3D Spatial Guidance in Multi-modal Landscapes}To validate exploration capabilities within higher-dimensional spaces and complex reward distributions, experiments were extended to a 3D volumetric space. This environment consists of multiple reward zones, constituting a multi-modal reward landscape characterized by highly attractive suboptimal local optima and a single global optimal target.

\begin{figure*}[h!]
    \centering
    \includegraphics[width=\textwidth]{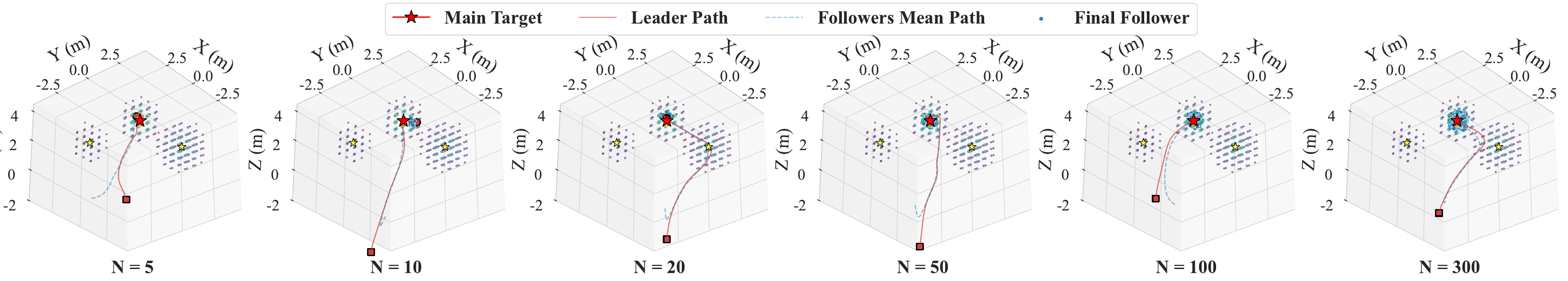}
    \caption{Visualization of trajectories across varying population scales (3D).}
    \label{fig:sec4}
\end{figure*}

As depicted in Fig.~\ref{fig:sec4}, the visualized trajectories indicate that in specific instances, the swarm is initially attracted by the gradient of the second-highest reward region, drifting toward the local optimum. However, the Leader demonstrates the capacity to escape local optima. Following a brief exploration of the suboptimal region, the Leader re-plans the trajectory, redirecting the swarm to converge upon the global optimum with the highest reward. This behavior suggests that the proposed strategy does not rely solely on greedy mechanisms but retains essential exploration and global planning capabilities during 3D navigation.

\subsection{Quantitative Results}
To quantify energy efficiency and motion smoothness, this study introduces the Average Cumulative Control Cost as an evaluation metric. This metric assesses the aggregate magnitude of control actions exerted by the agent throughout the task horizon. Formally, for an evaluation batch comprising $M$ episodes, $\mathcal{C}_{\text{avg}}$ is defined as the empirical mean of the cumulative quadratic control penalty:
\begin{equation}
    \mathcal{C}_{\text{avg}} = \frac{1}{M} \sum_{m=1}^{M} \left( \sum_{t=0}^{T_m-1} \lambda \| \mathbf{u}_t^{(m)} \|_2^2 \right),
\end{equation}
where $\mathbf{u}_t^{(m)}$ denotes the velocity vector of the leader at time step $t$ in the $m$-th episode, $T_m$ represents the episode duration, and $\lambda$ is the action cost weight. A lower $\mathcal{C}_{\text{avg}}$ value indicates that the agent effectively suppresses high-frequency oscillations and aggressive maneuvers, thereby achieving superior energy management while fulfilling task objectives.

\begin{table}[t!]

\begin{center}
\begin{small}
\begin{sc}
\renewcommand{\arraystretch}{1.25}
\begin{tabular}{lccccc}
\toprule
\textbf{N} & \textbf{Ours} & \textbf{TD3} & \textbf{DDPG} & \textbf{SAC} & \textbf{DQN} \\
\midrule
5   & \textbf{11.87} & 13.40 & 14.76& 13.02 & 67.63 \\
10  & 17.23 & \textbf{11.90}& 14.66 & 19.23 & 55.27 \\
20  & \textbf{12.41} & 18.71 & 16.95 & 37.80 & 72.75 \\
50  & 18.32 & \textbf{15.84} & 25.32 & 20.05 & 73.08 \\
100 & 19.43 & \textbf{18.79} & 31.04 & 30.01 & 72.85 \\
300 & \textbf{17.68} & 28.21 & 28.21 & 24.49 & 71.79 \\
\bottomrule
\end{tabular}
\caption{Average cumulative control cost $C_\text{avg}$ under different numbers of followers. Lower is better.}
\label{tab:follower_comparison}
\end{sc}
\end{small}
\end{center}
\vskip -0.1in
\end{table}

\section{Implementation Details}
\label{implement detail}
To ensure the reproducibility of our results and the fairness of the comparative analysis, this section provides a comprehensive description of the experimental setup, including computing resources, network architectures, baseline configurations, and hyperparameter settings.

\subsection{Computing Resources and Experimental Protocol}
To guarantee a fair evaluation, all experiments, including our proposed method and all baselines, were conducted on a unified hardware platform.
\begin{itemize}
    \item \textbf{Hardware:} A workstation equipped with a single NVIDIA GeForce RTX 4090 GPU.
    \item \textbf{Software:} Algorithms were implemented using PyTorch.
    \item \textbf{Statistical Significance:} We report the mean performance and standard deviation across \textbf{5 independent runs} with different random seeds for every task and algorithm.

    \item \textbf{Training Episodes:} The number of training episodes is adjusted according to the number of followers in order to ensure adequate convergence across different follower scales while keeping the computational budget tractable. Specifically, for follower counts $N=5,10,20,50,100,$ and $300$, the corresponding numbers of training episodes are set to $3000, 5000, 8000, 10000, 12000,$ and $15000$, respectively. In all experiments, the maximum episode length is fixed to $200$ steps. For DQN and other baseline algorithms, we additionally experimented with increasing both the number of training episodes and the episode length under the same environments to rule out potential performance limitations caused by insufficient training budgets. We observed no noticeable performance improvement from further increasing the training horizon, indicating that the baseline performance is not constrained by training duration, but rather by intrinsic limitations of the algorithms when handling large-scale continuous control tasks.

    \item \textbf{Code Availability:} We provide the complete implementation and experimental code at GitHub:
    \url{https://github.com/Gin990820/MFRLC}.
\end{itemize}

\subsection{Baseline Implementations and Fairness Settings}
We benchmark our approach against standard implementations of DDPG, DQN, TD3, and SAC. In addition, we evaluated PPO in the same simple 2D scenarios used for controlled comparisons and ablations; PPO consistently underperformed the reported baselines and our method, with less stable training in this non-stationary setting. We strictly adhere to the following settings to ensure fairness:

\paragraph{State Representation}
In our experimental comparison, the baseline algorithms are allowed to directly observe the full positions of all followers. As a result, their observation space consists of the leader’s state together with the complete set of follower positions, whose dimensionality grows linearly with the number of followers $N$. Additionally, to ensure a fairer comparison, we also modified the baseline code to guarantee consistency in the observation space with other mechanisms (results are shown in Appendix~\ref{comp}).

\paragraph{DQN Discretization for Continuous Control}
Since DQN is inherently designed for discrete action spaces, while the shepherding tasks operate in a two-dimensional continuous velocity space, we adopt a direction-aware action discretization strategy that maps continuous actions to a finite set of physically meaningful discrete motions. Specifically, we construct a discrete action set consisting of $9$ actions: $8$ directional movements corresponding to the cardinal and diagonal directions in the plane, together with a no-op (stationary) action. All non-zero actions are constrained to have the same magnitude $a_{\max}$. For diagonal movements, each velocity component is set to $a_{\max}/\sqrt{2}$ to ensure that the resulting velocity norm is consistent across all directions, thereby avoiding unintended bias toward diagonal actions. This discretization yields a compact yet expressive action space that captures the essential motion primitives, enabling DQN to operate stably and effectively in continuous control environments.

\subsection{Environment and Training Settings}
All quantitative results are obtained on the static target-guidance task (i). Episodes end only at the step limit (no early termination). For all methods, the evaluated checkpoint is the one with the highest training return. Each baseline was tuned separately; the final learning rates, batch size, discount factor and network sizes coincide with ours.

\subsection{Network Architectures}
For all actor-critic based algorithms (DDPG, TD3, SAC) and our method, we utilized consistent network architectures to rule out performance gains solely due to model capacity.

\begin{itemize}
    \item \textbf{Actor Network:} A multi-layer perceptron (MLP) consisting of 3 hidden layers with 256 units each, using ReLU activation.
    \item \textbf{Critic Network:} 3 hidden layers with 256 units (ReLU). For TD3 and SAC, double critic networks were employed as per standard practice.
\end{itemize}

\subsection{Details of OU Exploration}
\label{app:ou_exploration}

The Ornstein--Uhlenbeck (OU) process in Eq.~\eqref{eq:ou} is used only as action-space exploration noise for the Leader during training; it does not modify the Brownian perturbation in the follower dynamics or the environment transition model. To clarify the ``w/o OU'' ablation in Table~\ref{tab:ablation}, this variant replaces the temporally correlated OU noise with zero-mean uncorrelated Gaussian action noise under the same action bounds, i.e.,
\(u_k^{\mathrm{exp}}=\mathrm{clip}(\pi_\theta(s_k)+\sigma_e\eta_k,-U_{\max},U_{\max})\), where \(\eta_k\overset{\mathrm{i.i.d.}}{\sim}\mathcal N(0,I)\). For a fixed episode \(e\), the Gaussian perturbations are independent across time steps, and their standard deviation follows an episode-wise linear decay schedule,
\(\sigma_e=\sigma_{\mathrm{final}}+(\sigma_{\mathrm{start}}-\sigma_{\mathrm{final}})\max(0,(E_{\mathrm{decay}}-e)/E_{\mathrm{decay}})\),
with \(\sigma_{\mathrm{start}}=1.0\), \(\sigma_{\mathrm{final}}=0.1\), and \(E_{\mathrm{decay}}=2000\) in the reported configuration. The non-OU baseline was tuned separately with a dedicated hyperparameter sweep over the exploration scale, decay schedule, learning rate, batch size, and reward/action-cost scaling, and the reported results correspond to the best runs obtained for this variant. This ablation therefore compares temporally correlated action exploration against a tuned uncorrelated Gaussian alternative, rather than against an untuned weak baseline. The performance gap arises because the leader-follower system has inertial and delayed mean-field responses: independent Gaussian perturbations often produce jittery actions whose consecutive effects cancel out, causing the swarm to remain near secondary reward basins. In contrast, OU noise generates persistent exploratory velocities, which better match physical motion and help the leader discover trajectories that move the population out of local optima. When the Gaussian variant exhibits lower control cost in some runs, this should not be interpreted as better regulation, since premature convergence near a nearby secondary peak shortens the trajectory and reduces action effort while leaving the primary guidance objective unsolved. We did not evaluate parameter-space noise in this work; the present conclusion is restricted to temporally correlated versus uncorrelated action-space exploration.

\section{Ablation Study on Mean-Field Representation}
\label{repre}

Various methodologies are evaluated for constructing the mean-field representation $\psi(\mu_t)$, including the use of first and second moments, neural network-based mapping into a latent space, and the integration of a score function with first and second moments (the proposed method). All statistics below are computed from all $N$ followers.

\paragraph{Statistical Features} The first moment (mean) and second moment (variance) of the distribution serve as a low-dimensional compressed representation of $\mu_t^N$. This approach satisfies permutation invariance and approximates the fundamental geometric characteristics of the population distribution. Specifically, the mean-field representation is defined as a mapping $\psi: \mathcal{P}(\mathbb{R}^d) \to \mathbb{R}^{2d}$ composed of the following two statistics:

Estimated Mean:
\begin{equation}
\hat{m}_t = \frac{1}{N} \sum_{i=1}^{N} X_t^i.
\end{equation}
This term provides an approximate estimate of the distribution centroid, offering a macro-level reference of the population location for the leader.

Estimated Variance:
\begin{equation}
\hat{\sigma}_t^2 = \frac{1}{N} \sum_{i=1}^{N} (X_t^i - \hat{m}_t)^{\odot 2}\in\mathbb{R}^d.
\end{equation}
This term characterizes the dispersion level of the followers; $(\cdot)^{\odot 2}$ denotes the element-wise square, i.e., $\hat\sigma_t^2$ is the coordinate-wise (diagonal) variance.

\paragraph{DeepSet-Based Mean-Field Representation Learning}
To extract scale-agnostic mean-field representations from the micro-states of the follower population, this study evaluates DeepSet-based neural network architectures for encoding population states \cite{zaheer2017deep}. DeepSets represent a class of neural networks specifically designed for set-structured inputs, enabling the modeling of functions invariant to input permutations through the symmetric aggregation of element-wise features.

Formally, at each time step, the state of the followers is represented as an unordered set $\{X_1, \dots, X_N\}$, where $X^i \in \mathbb{R}^d$ denotes the spatial position of the $i$-th follower. This set is initially processed by a shared element-wise encoder $\phi(\cdot)$, which maps each individual position into a low-dimensional latent space. The mean-field representation term is expressed as:
\begin{equation}
\psi(\mu_k) = \rho \left( \frac{1}{N} \sum_{i=1}^{N} \phi(X_k^i) \right),
\end{equation}
where $\rho: \mathbb{R}^D \to \mathbb{R}^m$ is a decoder network designed to extract global representations for policy generation.

The aggregation process is insensitive to the ordering of the followers, which ensures the permutation invariance of the resulting representation and facilitates its application to population systems of variable scale. Through this formulation, policy learning bypasses direct dependence on the individual positions of all followers, instead utilizing a fixed-dimensional, differentiable, and learnable population statistic. This approach significantly enhances the scalability of the model in large-scale scenarios while preserving representational expressiveness.

\paragraph{Score-Based Mean-Field Representation} Although first and second moments provide coarse statistical features of the population distribution, they struggle to capture local density gradient information within complex topologies. To achieve precise guidance of the follower population, the leader must perceive the evolution direction of the distribution density in continuous space. Inspired by score-based generative models, a score function is introduced to characterize the mean-field term \cite{angiuli2023deep}, defined as the gradient of the log probability density function $p_t(x)$ of $\mu_t$:
\begin{equation}
s(t, x) = \nabla_x \log p_t(x) = \frac{\nabla_x p_t(x)}{p_t(x)}.
\end{equation}
Geometrically, $s(t, x)$ points toward the direction of the steepest increase in probability density. Incorporating this term into the observation space enables the leader to sense pressure or attraction gradients at specific locations. In practical applications, the true density function $p_t(x)$ is intractable; therefore, Kernel Density Estimation (KDE) is employed to approximate the continuous distribution:
\begin{equation}
\hat{p}_h(x) = \frac{1}{N} \sum_{i=1}^{N} K_h(x - X^i),
\end{equation}
where $K_h(z) = (2\pi h^2)^{-d/2} \exp\left(-\|z\|^2 / (2h^2)\right)$ denotes an isotropic Gaussian kernel with bandwidth $h$ ($h=0.5$ in all experiments).

By differentiating the expression above, the empirical score function at point $x$ is derived:
\begin{equation}
\hat{s}(x) = \nabla_x \log \hat{p}_h(x) = \frac{\sum_{i=1}^{N} \nabla_x K_h(x - X^i)}{\sum_{i=1}^{N} K_h(x - X^i)}.
\end{equation}
Based on the properties of the Gaussian kernel, $\nabla_x K_h(x - X^i) = -\frac{x - X^i}{h^2} K_h(x - X^i)$. Substituting this into the previous equation yields the final computation formula:
\begin{equation}
\hat{s}(x) = \frac{1}{h^2} \frac{\sum_{i=1}^{N} (X^i - x) \exp\left(-\frac{\|x - X^i\|^2}{2h^2}\right)}{\sum_{i=1}^{N} \exp\left(-\frac{\|x - X^i\|^2}{2h^2}\right)}.
\end{equation}

\paragraph{MFRLC} DeepSet-based neural network approaches necessitate auxiliary encoding and decoding networks, which expand the parameter space and impose significant computational overhead and convergence difficulties during training. To address these challenges, an augmented mean-field representation $\psi(\mu_k)$ is constructed by integrating statistical features with explicit physical interpretations (the first moment $\hat{m}$ and the second moment $\hat{\sigma}^2$) with an analytical score function $\hat{s}(\hat{m}_k)$ evaluated at the follower centroid.
The final observation for the leader is defined as: $s_k := \left( X_k^L,\, \hat{m}_k,\, \hat{\sigma}_k^2,\, \hat{s}(\hat{m}_k) \right)\in\mathbb{R}^{4d}$, i.e., $\psi(\mu_k)\in\mathbb{R}^{3d}$ and $p=3d$ in Eq.~\eqref{eq:leader_obs_sta}, with all statistics computed from all $N$ followers.
\begin{itemize}
    \item \textbf{Sufficiency:}
    The first-order moment $\hat{m}$ and the second-order moment $\hat{\sigma}^2$ summarize the centroid and dispersion, thereby capturing its low-frequency, global characteristics.
    The score function $\hat{s}(x)=\nabla_x \log \hat{p}_h(x)$ provides first-order geometric information of the density field.
     Evaluated at the centroid $\hat{m}_k$, the score vanishes for symmetric swarms and therefore reflects the asymmetry of the population shape.

    \item \textbf{Markov Property:}
    The follower population dynamics are governed by controlled SDEs, and the empirical measure $\mu_t^N$ converges weakly to a deterministic measure $\mu_t$ as $N\to\infty$.
    The evolution of $\mu_t$ is characterized by the Fokker--Planck equation
    \begin{equation}
        \partial_t \mu + \mathrm{div}\!\bigl(\mu\,\mathbf{v}\bigr)=\frac{\sigma^2}{2}\Delta \mu.
    \end{equation}
    Since the velocity field $\mathbf{v}$ depends only on the current $\mu_t$ and the Leader decision $u_k$, the transition kernel $\mathbb{P}(\mu_{t+\Delta t}\mid \mu_t,u_k)$ is independent of the history, which establishes the Markov property.
\end{itemize}

\begin{table*}[h!]
\vskip 0.15in
\begin{center}
\begin{small}
\renewcommand{\arraystretch}{1.2}
\setlength{\tabcolsep}{2pt}
\begin{tabular}{lcccccc}
\toprule
\textbf{Method} & \textbf{N=5} & \textbf{N=10} & \textbf{N=20} & \textbf{N=50} & \textbf{N=100} & \textbf{N=300} \\
\midrule
\textbf{Ours} & \textbf{0.20 $\pm$ 0.22} & \textbf{0.23 $\pm$ 0.30} & \textbf{0.42 $\pm$ 0.24} & \textbf{0.24 $\pm$ 0.17} & \textbf{0.09 $\pm$ 0.10} & \textbf{0.22 $\pm$ 0.10} \\

Statistical Feature & 2.02 $\pm$ 1.91 & 3.97 $\pm$ 0.10 & 2.13 $\pm$ 1.96 & 2.13 $\pm$ 1.94 & 3.98 $\pm$ 0.10 & 3.91 $\pm$ 0.10 \\

DeepSet & 0.24 $\pm$ 0.28 & 4.01 $\pm$ 0.36 & 2.00 $\pm$ 0.10 & 2.20 $\pm$ 1.84 & 2.20 $\pm$ 1.81 & 4.20 $\pm$ 0.69 \\

Score-based & 3.98 $\pm$ 0.14 & 2.03 $\pm$ 1.91 & 2.03 $\pm$ 1.88 & 1.82 $\pm$ 1.76 & 4.04 $\pm$ 0.10 & 4.00 $\pm$ 0.10 \\
\bottomrule
\end{tabular}
\caption{Ablation study on the mean-field representation under different numbers of followers. Final centroid-to-primary-target distance (lower is better); mean over 5 seeds $\pm$ standard deviation pooled over 5 seeds $\times$ 20 evaluation episodes.}
\label{tab:mfr}
\renewcommand{\arraystretch}{1.0}
\end{small}
\end{center}
\vskip -0.1in
\end{table*}

\begin{figure*}[h!]
    \centering
    \includegraphics[width=\textwidth]{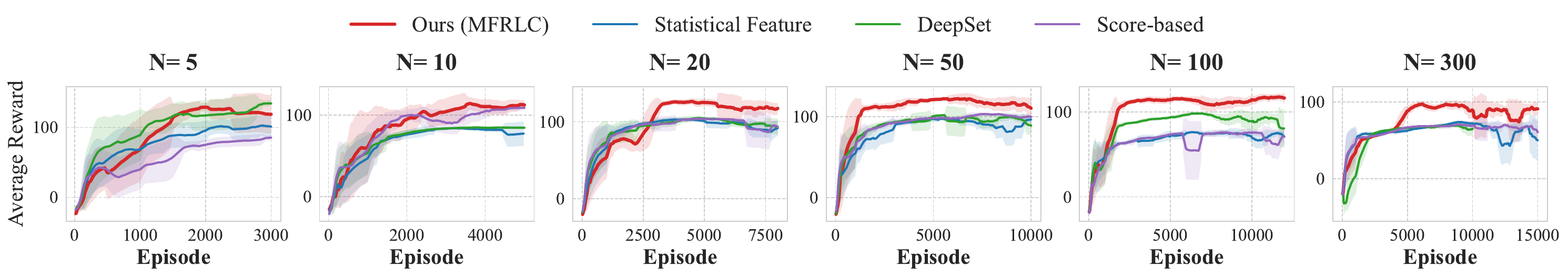}
    \caption{Training curves (mean episode return vs. episodes) of different mean-field representations (moments+score, moments only, score only, DeepSet).}
    \label{fig:reward-score}
\end{figure*}

The evaluation of various mean-field representations in the static target-guidance task (i) is conducted by measuring the terminal average distance between the follower population and the primary target (Table~\ref{tab:mfr}), alongside cumulative reward trajectories (Fig.~\ref{fig:reward-score}). The proposed mean field representation (Ours), which integrates analytical score functions with first and second moments, consistently outperforms baseline methodologies in terms of task completion and stability across all population scales. Specifically, at lower follower counts, baseline methods exhibit significant oscillations between the primary target and secondary peaks. While these methods occasionally reach the primary objective, they fail to maintain a stable state. As the population expands to $N=300$, all three baseline representations tend to converge toward secondary peaks proximal to the initial starting points, highlighting a lack of robust global guidance or local precision.

Analysis of the reward trajectories further substantiates these findings, as the proposed method achieves the highest rewards with minimal variance. While certain alternatives, such as the DeepSet or purely score-based methods, show comparable rewards or faster initial convergence at small scales, their performance deteriorates as the population size increases. This performance gap suggests that although score-based information provides essential local geometric gradients for precise coordination, it requires global statistical anchors provided by the first and second moments to avoid local minima in regions of flat density. Conversely, purely statistical features lack the high-resolution guidance necessary for complex navigation. The DeepSet approach, despite its theoretical expressiveness, suffers from increased training complexity and diminished scalability in large-scale scenarios compared to the proposed analytical combination.

\section{Ablation Study under Identical Observations}
\label{comp}

\begin{table*}[h!]
\vskip 0.15in
\begin{center}
\begin{small}
\renewcommand{\arraystretch}{1.2}
\setlength{\tabcolsep}{2pt}
\begin{tabular}{lcccccc}
\toprule
\textbf{Method} & \textbf{N=5} & \textbf{N=10} & \textbf{N=20} & \textbf{N=50} & \textbf{N=100} & \textbf{N=300} \\
\midrule
\textbf{Ours} & 0.20 $\pm$ 0.22 & 0.23 $\pm$ 0.30 & 0.42 $\pm$ 0.24 & 0.24 $\pm$ 0.17 & 0.09 $\pm$ 0.10 & 0.22 $\pm$ 0.10 \\
TD3 (Full State) & 4.04 $\pm$ 0.14 & 1.96 $\pm$ 1.85 & 1.99 $\pm$ 1.88 & 4.00 $\pm$ 0.10 & 3.90 $\pm$ 0.28 & 4.76 $\pm$ 0.57 \\
\midrule
DDPG (Mean-Field) & 0.13 $\pm$ 0.10 & 0.27 $\pm$ 0.14 & 0.29 $\pm$ 0.17 & 0.16 $\pm$ 0.10 & 0.22 $\pm$ 0.10 & 0.20 $\pm$ 0.10 \\
DDPG (Full State) & 4.32 $\pm$ 0.20 & 2.25 $\pm$ 1.53 & 3.95 $\pm$ 0.26 & 0.44 $\pm$ 0.20 & 2.02 $\pm$ 1.71 & 3.54 $\pm$ 0.62 \\
\midrule
DQN (Mean-Field) & 3.98 $\pm$ 0.36 & 2.61 $\pm$ 1.10 & 2.04 $\pm$ 1.88 & 2.71 $\pm$ 2.38 & 0.55 $\pm$ 0.20 & 2.77 $\pm$ 2.15 \\
DQN (Full State) & 2.96 $\pm$ 0.57 & 3.06 $\pm$ 2.37 & 1.77 $\pm$ 1.30 & 1.20 $\pm$ 0.80 & 3.54 $\pm$ 3.57 & 3.05 $\pm$ 0.39 \\
\midrule
SAC (Mean-Field) & 2.23 $\pm$ 1.87 & 3.85 $\pm$ 0.10 & 3.86 $\pm$ 0.10 & 2.44 $\pm$ 1.67 & 2.11 $\pm$ 1.94 & 1.60 $\pm$ 1.55 \\
SAC (Full State) & 3.77 $\pm$ 0.22 & 3.38 $\pm$ 2.96 & 3.82 $\pm$ 0.79 & 3.86 $\pm$ 0.28 & 4.46 $\pm$ 0.35 & 4.21 $\pm$ 0.32 \\
\bottomrule
\end{tabular}
\caption{Performance comparison of different models under different state settings. Final centroid-to-primary-target distance (lower is better); mean over 5 seeds $\pm$ standard deviation pooled over 5 seeds $\times$ 20 evaluation episodes.}
\label{tab:comp}
\renewcommand{\arraystretch}{1.0}
\end{small}
\end{center}
\vskip -0.1in
\end{table*}

To evaluate the contribution of the mean-field representation, standard baseline algorithms (DDPG, DQN, SAC) were augmented with the mean-field feature vector $\psi(\mu)$ employed in MFRLC, replacing their original full-state observations. All extraneous components, including potential-based reward shaping and Ornstein-Uhlenbeck exploration noise, were kept consistent to strictly decouple the impact of state representation from the algorithmic backbone. Table~\ref{tab:comp} reports the convergence performance across varying population scales, quantified by the distance to the primary target. Comparative analysis reveals a consistent pattern wherein algorithms utilizing the mean-field representation outperform their full-state counterparts across the majority of configurations. This advantage becomes increasingly pronounced as the follower population expands, demonstrating that the introduction of mean-field representation effectively reduces state dimensionality and stabilizes the learning process.

\begin{figure*}[h!]
    \centering
    \includegraphics[width=0.6\textwidth]{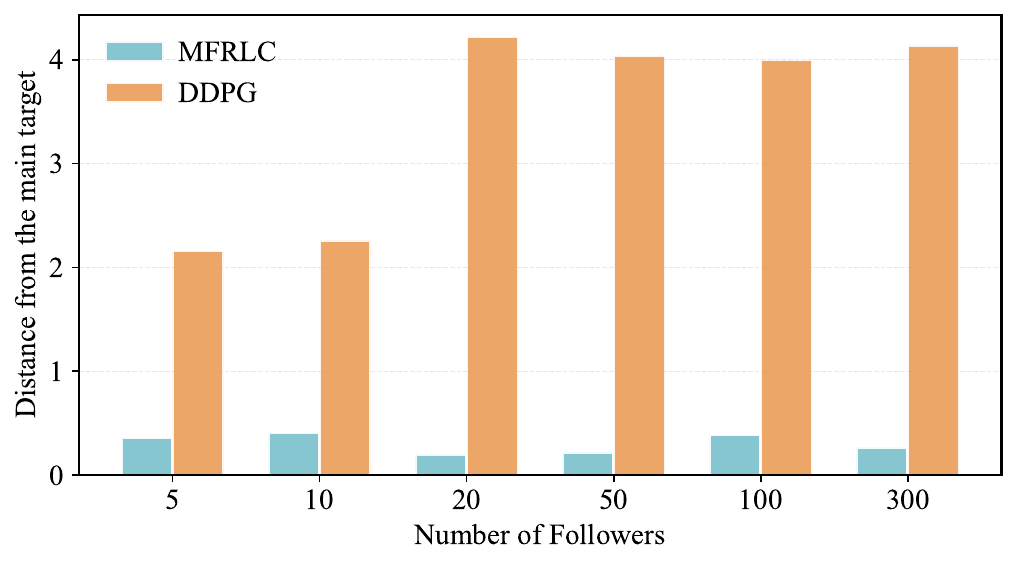}
    \caption{Average distance from the main target in a 3D environment.}
    \label{fig:3d_error}
\end{figure*}

While DDPG (Mean-Field) exhibits competitive performance in standard 2D navigation tasks (Table~\ref{tab:comp}), the inherent limitations of the DDPG backbone become apparent when the task is extended to 3D spatial guidance, as illustrated in Fig.~\ref{fig:3d_error}. The proposed MFRLC maintains consistent low-error convergence (final distance $\le 0.41$ at every tested $N$), whereas DDPG (Mean-Field) deteriorates drastically ($\ge 2.16$ at every tested $N$). This disparity indicates that while mean-field features mitigate input complexity, the specific architectural choices of MFRLC, specifically the TD3-based double-critic mechanism—are superior in addressing the overestimation bias and instability inherent to complex continuous 3D control tasks.

\section{Generalizability}
\label{gene}

\begin{figure*}[h!]
    \centering
    \includegraphics[width=0.8\textwidth]{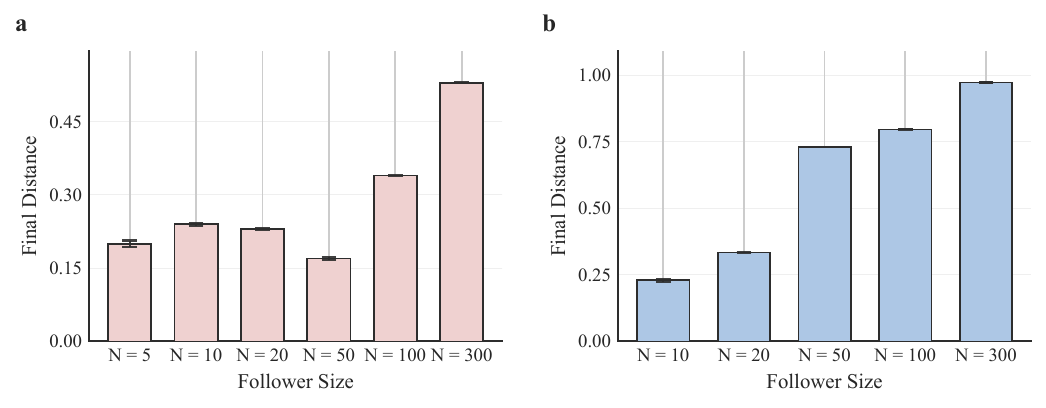}
    \caption{Generalization performance across varying population scales. The left figure is $N=5$, and the right figure is $N=10$. Bars show the final centroid-to-target distance; error bars show the variance pooled over 5 seeds $\times$ 20 evaluation episodes.}
    \label{fig:error}
\end{figure*}

To assess the generalization capabilities of the proposed model in variable-scale follower systems, policies trained at scales $N=5$ and $N=10$ are deployed in test environments spanning multiple orders of magnitude ($N \in \{5, 10, 20, 50, 100, 300\}$). Figure~\ref{fig:error} illustrates the average distance between the follower population centroid and the primary target at termination. The results demonstrate that although terminal bias exhibits a slight upward trend as the population scale increases, the overall performance remains stable and controllable across all test scenarios. Empirical data indicate that even when the population scale is expanded from $N=5$ during training to a large-scale scenario of $N=300$, the model maintains a low bias level ($0.53 \pm 0.02$, mean $\pm$ pooled standard deviation). This phenomenon suggests that the control strategy effectively abstracts away discrete fluctuations in agent counts, enabling efficient and robust zero-shot transfer across diverse population densities.

\section{Assumptions and Boundary Conditions}
\label{app:assumptions}

Let
\[
    b(x,x^L,\mu):=-\nabla_x V(x,x^L,\mu)
\]
be the follower drift, and let \(\sigma>0\) denote the diffusion coefficient in the follower SDE.
Throughout the theoretical appendices, we assume the following regularity conditions.

\begin{enumerate}
    \item \textbf{Bounded domain and control.}
    The follower state space \(\mathcal X\subset\mathbb R^d\) is a bounded domain with sufficiently smooth boundary \(\partial\mathcal X\), and the leader action space \(\mathcal U\) is compact. In particular,
    \[
        \|u\|_\infty\le U_{\max},\ \text{hence}\ \|u\|_2\le \sqrt{d}\,U_{\max},
        \qquad \forall u\in\mathcal U .
    \]

    \item \textbf{Initial distribution and noises.}
    The initial follower states \(X_0^{i,N}\) are i.i.d. with law \(\mu_0\), and the Brownian motions \(W_t^i\) are mutually independent and independent of the initial states.

    \item \textbf{Regularity of the follower drift.}
    There exists \(L_b>0\) such that, for all
    \(x,y,x^L,y^L\in\mathcal X\) and
    \(\mu,\nu\in\mathcal P(\mathcal X)\),
    \[
    \begin{aligned}
    \|b(x,x^L,\mu)-b(y,y^L,\nu)\|_2
    \le L_b\Bigl(
    &\|x-y\|_2
    + \|x^L-y^L\|_2 \\
    &+ W_1(\mu,\nu)
    \Bigr).
    \end{aligned}
    \]
    Moreover, \(b\) is uniformly bounded on \(\mathcal X\):
    \[
        \|b(x,x^L,\mu)\|_2\le B_b .
    \]
    In the implementation, nonsmooth distance-based interaction terms, such as collision-avoidance and safety-radius penalties, are smoothed or clipped near zero distance so that the induced drift satisfies the above Lipschitz and boundedness conditions.

    \item \textbf{Reward boundedness.}
    The unknown reward landscape \(g:\mathcal X\to\mathbb R\) is bounded and Lipschitz:
    \[
        |g(x)|\le g_{\max},
        \qquad
        |g(x)-g(y)|\le L_g\|x-y\|_2 .
    \]
    Here \(g\) denotes the spatial reward landscape; the scalar MDP reward is denoted separately by \(r_k\).

    \item \textbf{Feature regularity.}
    The mean-field feature map \(\psi:\mathcal P(\mathcal X)\to\mathbb R^p\) is Lipschitz:
    \[
        \|\psi(\mu)-\psi(\nu)\|_2
        \le
        L_\psi W_1(\mu,\nu).
    \]
    For KDE-based score features, this can be enforced by using a fixed bandwidth \(h>0\) and a denominator floor. Specifically, for
    \[
        \hat p_h(x)
        =
        \frac{1}{N}\sum_{i=1}^{N}
        K_h(x-X_t^i),
    \]
    we compute the regularized score as
    \[
        \hat s_h(x)
        =
        \frac{\nabla_x \hat p_h(x)}
        {\max\{\hat p_h(x),c_0\}},
        \qquad c_0>0 .
    \]
     The score is evaluated at the follower centroid \(\hat m(\mu)\), and the corresponding feature map \(\mu\mapsto \hat s_h(\hat m(\mu);\mu)\) is assumed to be Lipschitz under the same fixed-bandwidth and denominator-floor regularization.

    \item \textbf{No-flux boundary condition.}
    If \(\mathcal X\) has a boundary, the limiting measure is assumed to admit a density \(p_t\), i.e.,
    \[
        \mu_t(dx)=p_t(x)\,dx .
    \]
    The FPK equation is understood in conservation form
    \[
        \partial_t p_t(x)
        =
        -\nabla_x\cdot
        \left(
            p_t(x)b(x,X_t^L,\mu_t)
        \right)
        +
        \frac{\sigma^2}{2}\Delta_x p_t(x).
    \]
    Its probability flux is
    \[
        J_t(x)
        =
        p_t(x)b(x,X_t^L,\mu_t)
        -
        \frac{\sigma^2}{2}\nabla_x p_t(x).
    \]
    The reflecting/no-flux boundary condition is
    \[
        J_t(x)\cdot n(x)=0,
        \qquad x\in\partial\mathcal X,
    \]
    where \(n(x)\) is the outward unit normal vector on \(\partial\mathcal X\). Since \(b=-\nabla_xV\), this condition can equivalently be written as
    \[
\begin{gathered}
\Bigl(
    p_t(x)\nabla_x V(x,X_t^L,\mu_t)
    + \frac{\sigma^2}{2}\nabla_x p_t(x)
\Bigr)\cdot n(x)=0, \\
x\in\partial\mathcal X .
\end{gathered}
\]
\end{enumerate}

\section{Finite Empirical Measure Satisfies a Stochastic FPK Weak Form}

\label{prop:stochastic_fpk}
Let
\[
\mu_t^N = \frac{1}{N}\sum_{i=1}^N \delta_{X_t^{i,N}}
\]
denote the empirical measure of the follower population, and define the generator
\[
\mathcal{L}_{\mu,x^L}\varphi(x)
=
b(x,x^L,\mu)\cdot\nabla\varphi(x)
+
\frac{\sigma^2}{2}\Delta\varphi(x).
\]
Then, for any test function $\varphi\in C_b^2(\mathcal{X})$, the empirical measure satisfies the stochastic weak-form FPK equation
\[
d\langle \mu_t^N,\varphi\rangle
=
\bigl\langle
\mu_t^N,
\mathcal{L}_{\mu_t^N,X_t^L}\varphi
\bigr\rangle dt
+
dM_t^{N,\varphi},
\]
where
\[
M_t^{N,\varphi}
=
\frac{\sigma}{N}
\sum_{i=1}^N
\int_0^t
\nabla\varphi(X_s^{i,N})\cdot dW_s^i
\]
is a martingale. Moreover,
\[
\mathbb{E}
\left[
\sup_{0\le t\le T}
|M_t^{N,\varphi}|^2
\right]
\le
\frac{4\sigma^2 T\|\nabla\varphi\|_\infty^2}{N}.
\]
Consequently, the finite-particle system can be viewed as a deterministic FPK equation perturbed by an $O(N^{-1/2})$ stochastic fluctuation. As $N\to\infty$, the martingale term vanishes in $L^2$, and the limiting dynamics recover the deterministic mean-field FPK equation.

Applying It\^o's formula to $\varphi(X_t^{i,N})$ yields
\[
d\varphi(X_t^{i,N})
=
\nabla\varphi(X_t^{i,N})\cdot dX_t^{i,N}
+
\frac{1}{2}
\mathrm{Tr}
\left[
\sigma^2 I_d \nabla^2\varphi(X_t^{i,N})
\right]dt.
\]
Substituting the particle dynamics
\[
dX_t^{i,N}
=
b(X_t^{i,N},X_t^L,\mu_t^N)dt
+
\sigma dW_t^i,
\]
we obtain
\[
\begin{aligned}
d\varphi(X_t^{i,N})
={}&
b(X_t^{i,N},X_t^L,\mu_t^N)
\cdot\nabla\varphi(X_t^{i,N})\,dt \\
&+
\frac{\sigma^2}{2}
\Delta\varphi(X_t^{i,N})\,dt \\
&+
\sigma\nabla\varphi(X_t^{i,N})
\cdot dW_t^i .
\end{aligned}
\]
Averaging over $i=1,\dots,N$ gives
\[
d\langle\mu_t^N,\varphi\rangle
=
\bigl\langle
\mu_t^N,
\mathcal{L}_{\mu_t^N,X_t^L}\varphi
\bigr\rangle dt
+
\frac{\sigma}{N}
\sum_{i=1}^N
\nabla\varphi(X_t^{i,N})\cdot dW_t^i.
\]
Hence,
\[
M_t^{N,\varphi}
=
\frac{\sigma}{N}
\sum_{i=1}^N
\int_0^t
\nabla\varphi(X_s^{i,N})\cdot dW_s^i
\]
is a martingale.

Its quadratic variation satisfies
\[
\langle M^{N,\varphi}\rangle_t
=
\frac{\sigma^2}{N^2}
\sum_{i=1}^N
\int_0^t
\|\nabla\varphi(X_s^{i,N})\|^2ds
\le
\frac{\sigma^2T\|\nabla\varphi\|_\infty^2}{N}.
\]

Finally, by Doob's martingale inequality,
\[
\mathbb{E}
\left[
\sup_{0\le t\le T}
|M_t^{N,\varphi}|^2
\right]
\le
4\mathbb{E}
\left[
\langle M^{N,\varphi}\rangle_T
\right]
\le
\frac{4\sigma^2T\|\nabla\varphi\|_\infty^2}{N}.
\]

It does not hold exactly for finite \(N\). A finite system satisfies a stochastic weak formulation with an additional martingale term, whereas Eq.~\eqref{eq:fpk} corresponds to the deterministic limiting equation as \(N \to \infty\).

\section{Theoretical Justification of Reward Shaping}
\label{prbs}
In this section, we address the theoretical validity of the proposed Potential-Based Reward Shaping (PBRS) mechanism, specifically focusing on the definition of the potential function and the concerns regarding information leakage and policy invariance.

\paragraph{No Information Leakage}
A critical requirement for valid reward shaping in unknown environments is that the shaping term must not rely on privileged information (e.g., the global gradient of $R(x)$ or the location of the goal) that is unavailable to the agent. Our formulation satisfies this constraint. The term $F_k = \beta [\gamma \Psi(s_{k+1}) - \Psi(s_k)]$ relies exclusively on:
$\Psi(s_k)$: The reward signal already received and stored by the agent at step $k$. $\Psi(s_{k+1})$: The reward signal received upon transitioning to step $k+1$.
The agent computes the shaping reward post-transition. It does not query the underlying function $R(x)$ for unvisited states, nor does it require the gradient $\nabla R(x)$. Therefore, the potential relies solely on the accessible information history and does not leak any oracle knowledge about the unknown landscape.

\paragraph{Policy Invariance}

Let the original MDP be
\(
M = \langle \mathcal{S}, \mathcal{U}, \mathcal{P}, R, \gamma \rangle
\),
with optimal action-value function \(Q_M^*(s,u)\) and optimal policy
\(
\pi_M^*(s) = \arg\max_{u \in \mathcal{U}} Q_M^*(s,u).
\)
We introduce a potential-based shaping term defined by a potential function \(\Psi : \mathcal{S} \to \mathbb{R}\):
\[
F(s,u,s') = \gamma \Psi(s') - \Psi(s),
\]
and construct the shaped MDP
\(
M' = \langle \mathcal{S}, \mathcal{U}, \mathcal{P}, R', \gamma \rangle
\),
where the shaped reward is
\[
R'(s,u,s') = R(s,u,s') + F(s,u,s')
           = R(s,u,s') + \gamma \Psi(s') - \Psi(s).
\]
We establish the relationship between the optimal \(Q\)-functions in \(M\) and \(M'\) by proving that
\[
Q_{M'}^*(s,u) = Q_M^*(s,u) - \Psi(s), \quad \forall (s,u)\in\mathcal{S}\times\mathcal{U}.
\]

For the original MDP \(M\), the Bellman optimality equation is
\[
Q_M^*(s,u) = \mathbb{E}_{s' \sim \mathcal{P}(\cdot \mid s,u)}
\Bigl[ R(s,u,s') + \gamma \max_{u' \in \mathcal{U}} Q_M^*(s',u') \Bigr].
\]
For the shaped MDP \(M'\), the optimal \(Q\)-function satisfies
\[
Q_{M'}^*(s,u) = \mathbb{E}_{s' \sim \mathcal{P}(\cdot \mid s,u)}
\Bigl[ R'(s,u,s') + \gamma \max_{u' \in \mathcal{U}} Q_{M'}^*(s',u') \Bigr].
\]

Substituting \(R'(s,u,s') = R(s,u,s') + \gamma \Psi(s') - \Psi(s)\) and the candidate relation
\(Q_{M'}^*(s,u) = Q_M^*(s,u) - \Psi(s)\) into the right-hand side yields
\begin{align*}
\mathrm{RHS}
&= \mathbb{E}_{s'}\left[
\begin{aligned}
& R(s,u,s')+\gamma\Psi(s')-\Psi(s) \\
&\quad
+\gamma\max_{u'}
\bigl(Q_M^*(s',u')-\Psi(s')\bigr)
\end{aligned}
\right] \\
&= \mathbb{E}_{s'}\left[
\begin{aligned}
& R(s,u,s')+\gamma\Psi(s')-\Psi(s) \\
&\quad
+\gamma\Bigl(
\max_{u'}Q_M^*(s',u')-\Psi(s')
\Bigr)
\end{aligned}
\right] \\
&= \mathbb{E}_{s'}\Bigl[
R(s,u,s')
+\gamma\max_{u'}Q_M^*(s',u')
-\Psi(s)
\Bigr] \\
&= \mathbb{E}_{s'}\Bigl[
R(s,u,s')
+\gamma\max_{u'}Q_M^*(s',u')
\Bigr]
-\Psi(s) \\
&= Q_M^*(s,u)-\Psi(s) \\
&= \mathrm{LHS}.
\end{align*}
The second line follows since \(\Psi(s')\) is independent of \(u'\), implying
\(
\max_{u'}(Q_M^*(s',u')-\Psi(s'))=\max_{u'}Q_M^*(s',u')-\Psi(s').
\)
Therefore, \(Q_{M'}^*(s,u) = Q_M^*(s,u) - \Psi(s)\) holds.

Finally, the optimal policy in \(M'\) is
\begin{align*}
\pi_{M'}^*(s)
&= \arg\max_{u \in \mathcal{U}} Q_{M'}^*(s,u)
 = \arg\max_{u \in \mathcal{U}} \bigl(Q_M^*(s,u) - \Psi(s)\bigr) \\
&= \arg\max_{u \in \mathcal{U}} Q_M^*(s,u)
 = \pi_M^*(s),
\end{align*}
since \(\Psi(s)\) depends only on the state \(s\) and thus acts as an additive constant in the \(\arg\max\). For finite-horizon tasks, the same invariance holds when the terminal potential is fixed or included in the terminal reward.

\section{Finite-Population Return Approximation}
\label{app:return_bound}

This section provides a return-level approximation result showing that, for any fixed
Lipschitz leader policy, the return evaluated in the finite-particle Euler--Maruyama
simulator converges to the return of the limiting mean-field system. We denote the
unknown reward landscape by \(g:\mathcal X\to\mathbb R\), and write
\[
    \langle \mu,g\rangle := \int_{\mathcal X} g(x)\,\mu(dx).
\]

Let the mean-field leader state be
\[
    s_k=(X_k^L,\psi(\mu_k)),
\]
and the finite-population, time-discretized leader state be
\[
    s_k^{N,\Delta t}
    =
    \left(X_k^{L,N,\Delta t},\psi(\mu_k^{N,\Delta t})\right).
\]
For a fixed leader policy \(\pi:S\to\mathcal U\), define
\[
    u_k=\pi(s_k),
    \qquad
    u_k^{N,\Delta t}=\pi(s_k^{N,\Delta t}).
\]
We assume that \(\pi\) is Lipschitz continuous:
\[
    \|\pi(s)-\pi(s')\|
    \le
    L_\pi\|s-s'\|,
    \qquad \forall s,s'\in S.
\]

\paragraph{Observable Approximation Condition}
The return bound only requires approximation of the observables used by the leader:
the leader position, the compressed mean-field feature, and the population reward.
Specifically, for any finite horizon \(K\), assume that there exists a constant
\(C_{\mathrm{obs},K,\pi}>0\), independent of \(N\) and \(\Delta t\), such that for all
\(k=0,\ldots,K\),
\begin{equation}
\label{eq:observable_error}
\begin{aligned}
&\mathbb E\Bigl[
    \|X_k^{L,N,\Delta t}-X_k^L\| \\
&\qquad
    + \|\psi(\mu_k^{N,\Delta t})
    - \psi(\mu_k)\| \\
&\qquad
    + \bigl|
        \langle \mu_k^{N,\Delta t},g\rangle
        - \langle \mu_k,g\rangle
      \bigr|
\Bigr] \\
&\qquad\le
C_{\mathrm{obs},K,\pi}
\Bigl(
    N^{-1/2}+(\Delta t)^{1/2}
\Bigr).
\end{aligned}
\end{equation}
Under the regularity assumptions in Appendix~\ref{app:assumptions}, this condition is the standard
observable-level consequence of propagation of chaos for weakly interacting
McKean--Vlasov particles and the strong order-\(1/2\) Euler--Maruyama
time-discretization error. The \(N^{-1/2}\) term is stated for the fixed observables
used in the return. If one instead requires a full \(W_1\)-distance bound for empirical
measures in a continuous high-dimensional space, the finite-\(N\) rate should be
replaced by the corresponding empirical-measure rate.

\begin{theorem}[Finite-population return approximation]
\label{thm:return_gap}
Assume that the action space is bounded, i.e.,
\[
    \|u\|_\infty\le U_{\max}\ (\text{so } \|u\|_2\le\sqrt{d}\,U_{\max}), \qquad \forall u\in\mathcal U,
\]
and that the observable approximation condition~\eqref{eq:observable_error} holds.
Define the finite-population discounted return
\[
    J_{N,\Delta t}(\pi)
    =
    \mathbb E
    \left[
        \sum_{k=0}^{K-1}
        \gamma^k r_k^{N,\Delta t}
    \right],
\]
where
\[
    r_k^{N,\Delta t}
    =
    \langle \mu_{k+1}^{N,\Delta t},g\rangle
    -
    \lambda\|u_k^{N,\Delta t}\|_2^2,
\]
and define the limiting mean-field discounted return
\[
    J(\pi)
    =
    \mathbb E
    \left[
        \sum_{k=0}^{K-1}
        \gamma^k r_k
    \right],
\]
where
\[
    r_k
    =
    \langle \mu_{k+1},g\rangle
    -
    \lambda\|u_k\|_2^2.
\]
Then there exists a constant \(C_{K,\pi}>0\), independent of \(N\) and \(\Delta t\),
such that
\[
    \left|
        J_{N,\Delta t}(\pi)-J(\pi)
    \right|
    \le
    C_{K,\pi}
    \left(
        N^{-1/2}+(\Delta t)^{1/2}
    \right).
\]

Moreover, if the observable approximation condition~\eqref{eq:observable_error}
holds uniformly for all \(k\ge0\) with a constant \(C_{\mathrm{obs},\pi}\), then in the
infinite-horizon discounted setting,
\[
    \left|
        J_{N,\Delta t}(\pi)-J(\pi)
    \right|
    \le
    \frac{C_\pi}{1-\gamma}
    \left(
        N^{-1/2}+(\Delta t)^{1/2}
    \right),
\]
where \(C_\pi>0\) is independent of \(N\) and \(\Delta t\).
\end{theorem}

\begin{proof}
For each time step \(k\), by the reward definitions,
\[
\begin{aligned}
\left|
    r_k^{N,\Delta t}-r_k
\right|
&\le
\left|
    \langle \mu_{k+1}^{N,\Delta t},g\rangle
    -
    \langle \mu_{k+1},g\rangle
\right|  \\
&\quad
+
\lambda
\left|
    \|u_k^{N,\Delta t}\|_2^2
    -
    \|u_k\|_2^2
\right|.
\end{aligned}
\]
The first term is directly controlled by
\eqref{eq:observable_error}. For the control-cost term, boundedness of the action
space gives
\[
\begin{aligned}
\left|
    \|u_k^{N,\Delta t}\|_2^2
    - \|u_k\|_2^2
\right|
&\le
\left(
    \|u_k^{N,\Delta t}\|_2
    + \|u_k\|_2
\right)
\|u_k^{N,\Delta t}-u_k\|_2 \\
&\le
2\sqrt{d}\,U_{\max}
\|u_k^{N,\Delta t}-u_k\|_2 .
\end{aligned}
\]
Since \(u_k^{N,\Delta t}=\pi(s_k^{N,\Delta t})\) and
\(u_k=\pi(s_k)\), the Lipschitz continuity of \(\pi\) implies
\[
    \|u_k^{N,\Delta t}-u_k\|_2
    \le
    L_\pi
    \|s_k^{N,\Delta t}-s_k\|.
\]
Using the definition of the compressed leader state,
\[
\begin{aligned}
    \|s_k^{N,\Delta t}-s_k\|
    &\le
    \|X_k^{L,N,\Delta t}-X_k^L\|
    +
    \|\psi(\mu_k^{N,\Delta t})-\psi(\mu_k)\|.
\end{aligned}
\]
Combining the above inequality with
\eqref{eq:observable_error}, we obtain
\[
    \mathbb E
    \left[
        |r_k^{N,\Delta t}-r_k|
    \right]
    \le
    C_{r,K,\pi}
    \left(
        N^{-1/2}+(\Delta t)^{1/2}
    \right),
\]
where one may take, for example,
\[
    C_{r,K,\pi}
    =
    \left(
        1+2\sqrt{d}\,\lambda U_{\max}L_\pi
    \right)
    C_{\mathrm{obs},K,\pi}.
\]
Therefore,
\[
\begin{aligned}
\left|
    J_{N,\Delta t}(\pi)-J(\pi)
\right|
&=
\left|
    \mathbb E
    \left[
        \sum_{k=0}^{K-1}
        \gamma^k
        \left(
            r_k^{N,\Delta t}-r_k
        \right)
    \right]
\right|  \\
&\le
\sum_{k=0}^{K-1}
\gamma^k
\mathbb E
\left[
    |r_k^{N,\Delta t}-r_k|
\right]  \\
&\le
C_{r,K,\pi}
\left(
    \sum_{k=0}^{K-1}\gamma^k
\right)
\left(
    N^{-1/2}+(\Delta t)^{1/2}
\right).
\end{aligned}
\]
Setting
\[
    C_{K,\pi}
    =
    C_{r,K,\pi}
    \sum_{k=0}^{K-1}\gamma^k
\]
proves the finite-horizon result.

For the infinite-horizon discounted setting, if
\eqref{eq:observable_error} holds uniformly over all \(k\ge0\), the same argument
yields a time-uniform constant
\[
    C_{\pi}
    =
    \left(
        1+2\sqrt{d}\,\lambda U_{\max}L_\pi
    \right)
    C_{\mathrm{obs},\pi}.
\]
Thus,
\[
\begin{aligned}
\left|
    J_{N,\Delta t}(\pi)-J(\pi)
\right|
&\le
\sum_{k=0}^{\infty}
\gamma^k
C_{\pi}
\left(
    N^{-1/2}+(\Delta t)^{1/2}
\right)  \\
&=
\frac{C_{\pi}}{1-\gamma}
\left(
    N^{-1/2}+(\Delta t)^{1/2}
\right).
\end{aligned}
\]
This completes the proof.
\end{proof}

\paragraph{Extension to Shaped Rewards}
The same argument applies to the shaped reward
\[
    \tilde r_k
    =
    r_k
    +
    \beta
    \left[
        \gamma\Psi(s_{k+1})-\Psi(s_k)
    \right],
\]
provided that the potential \(\Psi\) is bounded and Lipschitz with respect to the
leader state used in the proof. In that case, the return gap has the same order, with
a different constant depending on \(\beta\), \(\gamma\), and the Lipschitz constant of
\(\Psi\).

\section{Algorithm Pseudocode}
\label{app:alg}

\begin{algorithm}[h!]
   \caption{Mean Field Reinforcement Learning Control (MFRLC).}
   \label{alg:SMF-RL}
\begin{algorithmic}[1]
   \STATE {\bf Require:} Follower potential function $V(x, X^L, \mu)$ and noise intensity $\sigma$;
   \STATE {\bf Require:} Reward landscape $R(x)$ (unknown to the Leader);
   \STATE {\bf Require:} TD3 hyperparameters: $\eta_a, \eta_c, \gamma, \tau, d_{\text{delay}}, \{\sigma_{\text{TD3}}, c, \theta_{\mathrm{ou}}, \sigma_{\mathrm{ou}}, \alpha_k\}$; reward weights $\lambda, \beta$.

   \STATE {\bf Initialization:}
   \STATE Initialize Actor $\pi_\theta$ and two Critics $Q_{\phi_1}, Q_{\phi_2}$ with random weights $\theta, \phi_1, \phi_2$.
   \STATE Initialize target networks $\bar{\theta} \leftarrow \theta$, $\bar{\phi}_1 \leftarrow \phi_1$, $\bar{\phi}_2 \leftarrow \phi_2$.
   \STATE Initialize replay buffer $\mathcal{D}$.

   \FOR{each episode}
      \STATE Initialize leader position $X_0^L$ and $N$ follower particles $\{X_0^i\}_{i=1}^N$.
      \STATE Compute initial state $s_0 = (X_0^L, \psi(\mu_0^N))$.
      \FOR{$k = 0$ {\bf to} $K-1$}
         \STATE {\bf Step 1: Leader Action Selection}
         \STATE $u_k = \mathrm{clip}(\pi_\theta(s_k) + \alpha_k\eta_k, -U_{\max}, U_{\max})$, with OU noise $\eta_k$ as in Eq.~\eqref{eq:ou}.

         \STATE {\bf Step 2: Follower System Evolution}
         \STATE $X_{k+1}^L = X_k^L + u_k \Delta t$.
         \FOR{each follower $i \in \{1,\dots,N\}$}
            \STATE Compute drift: $b_k^{i} = - \nabla_x \hat{V}(X_k^i, X_{k+1}^L, \mu_k^N)$.
            \STATE $X_{k+1}^i = X_k^i + b_k^{i} \Delta t + \sigma \sqrt{\Delta t}\,\xi_k^i, \quad \xi_k^i \sim \mathcal{N}(0, I_d)$.
         \ENDFOR

         \STATE {\bf Step 3: State Observation and Reward Computation}
         \STATE $s_{k+1} = (X_{k+1}^L, \psi(\mu_{k+1}^N))$.
         \STATE $\tilde r_k = \bar R^N_{k+1} - \lambda\|u_k\|^2 + \beta[\gamma\Psi(s_{k+1})-\Psi(s_k)]$, with $\Psi(s_k)=\bar R^N_k$.
         \STATE Store transition $(s_k, u_k, \tilde r_k, s_{k+1})$ in $\mathcal{D}$.

         \STATE {\bf Step 4: TD3 Policy Update}
         \STATE Sample mini-batch of size $B$: $\{(s,u,r,s')\}$ from $\mathcal{D}$.
         \STATE $\tilde{u} = \mathrm{clip}(\pi_{\bar{\theta}}(s') + \mathrm{clip}(\mathcal{N}(0,\sigma_{\text{TD3}}^2), -c, c), -U_{\max}, U_{\max})$.
         \STATE $y = r + \gamma \min_{j=1,2} Q_{\bar{\phi}_j}(s', \tilde{u})$.
         \STATE Update critics: $\phi_j \leftarrow \arg\min_{\phi_j} \frac{1}{B} \sum (Q_{\phi_j}(s,u) - y)^2, \quad j=1,2$.

         \IF{$k \bmod d_{\text{delay}} = 0$}
            \STATE Update actor: $\nabla_\theta J(\theta) \approx \frac{1}{B} \sum \nabla_u Q_{\phi_1}(s,u)|_{u=\pi_\theta(s)} \nabla_\theta \pi_\theta(s)$.
            \STATE Update target networks: $\bar{\theta} \leftarrow \tau \theta + (1-\tau)\bar{\theta}, \bar{\phi}_j \leftarrow \tau \phi_j + (1-\tau)\bar{\phi}_j$.
         \ENDIF
      \ENDFOR
   \ENDFOR
   \STATE {\bf Output:} Optimized leader policy $\pi_\theta$.
\end{algorithmic}
\end{algorithm}

\section{Definition of Potential Function}
\label{potential}

The guidance potential is designed in a quadratic form, modeling a long-range feedback controller that pulls followers toward the Leader position $X_t^L$:
\begin{equation}
    V_{\mathrm{g}}(x, X_t^L) = w_g \,\|x - X_t^L\|^2 .
\end{equation}

To capture mean-field interaction, the cohesion potential is defined as the squared Euclidean distance between an individual and the first moment (centroid) of the population:
\begin{equation}
    V_{\mathrm{c}}(x, \mu_t) = w_f \,\bigl\|x - \mathbb{E}_{\mu_t}[x]\bigr\|^2,
\end{equation}
where $\mathbb{E}_{\mu_t}[x]$ denotes the centroid of the flock; for the $N$-particle system, $\mathbb{E}_{\mu^N_t}[x]=\frac{1}{N}\sum_{j=1}^N X_t^j$.

The collision-avoidance term is composed of two piecewise-quadratic ($C^1$) penalty functions, which are activated only when a follower enters a safety radius.
\textbf{(A) Internal exclusion}:
\begin{equation}
    V_{\mathrm{int}}^{i,N}
=
\frac{w_c}{N}
\sum_{j \neq i}
\left[
d_{\mathrm{safe}} - \|X_i - X_j\|
\right]_+^2.
\end{equation}
\textbf{(B) Leader avoidance}:
\begin{equation}
    V_{\mathrm{lead}}(x, X_t^L)
= w_l \,\max\!\bigl(0,\, d_{\mathrm{safe}}^L - \|x - X_t^L\|\bigr)^2,
\end{equation}
where $d_{\mathrm{safe}}^L$ is the physical radius of the Leader.

\section{Training Time}
\label{time}

\begin{figure}[h!]
    \centering
    \includegraphics[width=\linewidth]{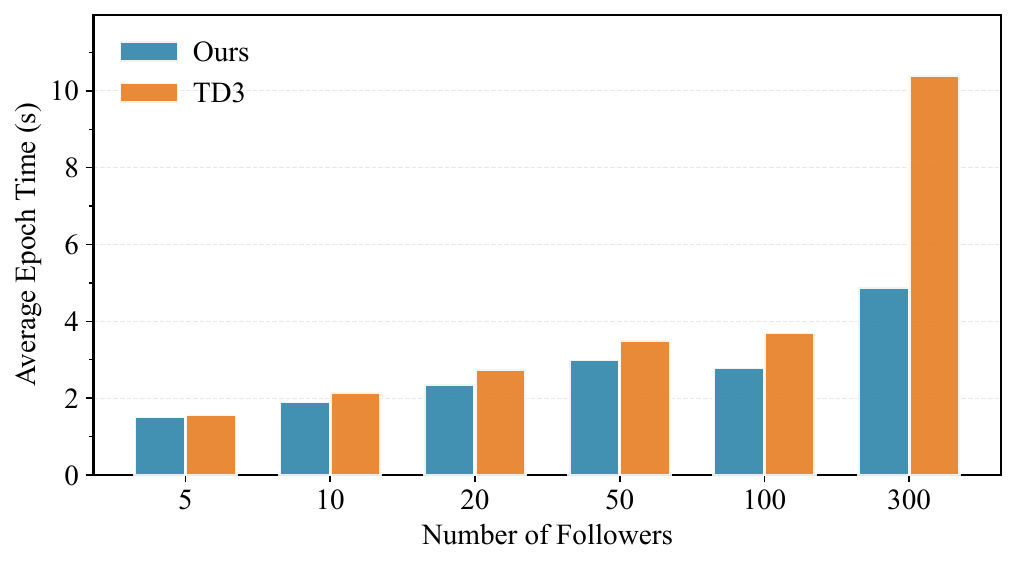}
    \caption{Average wall-clock time per training epoch of MFRLC and full-state TD3 versus the number of followers $N$.}
    \label{fig:time_diff}
\end{figure}

To quantify the computational overhead associated with distinct state representations, the average training epoch time for MFRLC and the Full-State TD3 baseline was recorded across varying population scales, as illustrated in Fig.~\ref{fig:time_diff}. The data reveal a distinct divergence in computational scalability between the two methodologies. In low-density settings ($N \le 20$), the disparity in computational cost remains negligible (e.g., at $N=5$, MFRLC requires $1.52s$ versus $1.56s$ for the baseline). This behavior is attributed to the fact that the dimensionality of the full-state input ($2N$) has not yet reached the computational bottleneck of the neural network forward pass. Furthermore, the accelerated convergence and enhanced policy stability of MFRLC reduce ineffective long-horizon exploration within suboptimal regions, thereby partially offsetting the additional overhead incurred by feature extraction.

As the population grows ($N=300$), computational costs exhibit markedly divergent growth trajectories. The training time for the baseline escalates precipitously, surging from $1.56s$ at $N=5$ to $10.41s$ at $N=300$, which demonstrates a strong dependency on population size and directly reflects the computational burden inherent in processing high-dimensional state spaces. In contrast, MFRLC demonstrates sub-linear growth characteristics, requiring only $4.89s$ at $N=300$. By virtue of the mean-field representation, which maps high-dimensional inputs to dimensionally invariant statistical features, MFRLC successfully decouples neural network inference time from the population magnitude, substantiating its computational efficiency and engineering scalability in large-scale swarm control tasks.

\end{document}